\pdfoutput=1
\documentclass{article}

\usepackage[dblblindworkshop,final]{neurips_2026}
\workshoptitle{New in Machine Learning (NewInML) at NeurIPS 2026}
\makeatletter
\renewcommand{\@noticestring}{NewInML Workshop at the 40th Conference on Neural Information Processing Systems (NeurIPS 2026), Paris, France, 2026.}
\makeatother

\usepackage[utf8]{inputenc}
\usepackage[T1]{fontenc}
\usepackage{amsmath,amssymb,amsthm,mathtools}
\usepackage{array}
\usepackage{booktabs}
\usepackage{graphicx}
\usepackage{microtype}
\usepackage{xcolor}
\usepackage{url}
\usepackage{hyperref}

\hypersetup{
  hidelinks,
  pdftitle={Adaptive Hierarchical Robust Model Selection: The Cost of Certification under Grouped Evaluation},
  pdfauthor={Denali Archer, Frederik Kelbel}
}

\newtheorem{theorem}{Theorem}
\newtheorem{lemma}{Lemma}
\DeclareMathOperator*{\argmin}{arg\,min}
\DeclareMathOperator*{\argmax}{arg\,max}
\newcommand{\M}{\mathcal{M}}
\newcommand{\Q}{\mathcal{Q}}
\newcommand{\E}{\mathcal{E}}
\newcommand{\C}{\mathcal{C}}
\newcommand{\RRlo}{\underline{\Gamma}}
\newcommand{\RRhi}{\overline{\Gamma}}

\title{Adaptive Hierarchical Robust Model Selection: The Cost of Certification under Grouped Evaluation}
\author{%
  Denali Archer \\
  Department of Genetics \\
  University of Cambridge \\
  \texttt{daa46@cam.ac.uk}
  \And
  Frederik Kelbel \\
  Department of Computing \\
  Imperial College London \\
  \texttt{f.kelbel@ic.ac.uk}
}

\begin{document}
\maketitle

\begin{abstract}
Selecting a probabilistic classifier is difficult when evaluation labels are
costly and related observations must be assessed together. We introduce
Adaptive Hierarchical Robust Model Selection (A-HRMS), which selects from a
fixed model library using Brier risk. It treats related observations as
indivisible groups, allows unequal weights within a finite evaluation set, and
protects against prespecified changes in the relative importance of biological
contexts. Time-uniform confidence bounds support three outputs: all retained
models, one fixed model, or a randomized choice among models. Randomization
draws one model rather than averaging predictions, and its guarantee controls
expected robust regret. At the retrospective tolerance \(\epsilon=.05\), where
\(\epsilon\) is the maximum allowed worst-case excess Brier risk relative to
the best library candidate, randomized output reduced mean evaluation
from 82.6\% to 79.3\% of roots in a
transposable-element frame and from 80.8\% to 75.2\% and 84.1\% to 79.2\% of
wells in two RxRx1 replays, with savings in every tested order. The randomized strategy did
not consistently improve held-out risk, and simpler
acquisition rules were sometimes cheaper. A-HRMS therefore lowers
certification cost by changing the permitted output, rather than by universally
improving acquisition or prediction.
\end{abstract}

\section{Introduction}
\label{sec:intro}

Suppose we want to compare a fixed library of probabilistic models on an
evaluation dataset whose labels have not yet been revealed. Once a label is
revealed, we can calculate the Brier loss of every candidate for that item.
Some items are related and must be evaluated together. We call each such group
a \emph{dependency root}; revealing a root provides all its labels and model
losses. Model performance is tracked separately across transposable-element
(TE) families in the genomic application
\citep{fernandes2020repeatbrowser,du2024regulatory} and across cell types in
the cellular application. The prespecified items, roots, batches, contexts,
models, predictions, and weights together define the fixed evaluation problem,
which we call the finite evaluation frame.

A-HRMS asks how many complete groups must be evaluated before a choice from a
fixed model library can be certified. It combines unequal item weights,
adaptive without-replacement group reveals, and regret under prespecified
shifts in the importance of contexts. The same anytime bounds certify three
different outputs: every retained model, one fixed model, or the expected risk
of drawing one model at random. The method uses existing confidence-sequence
and minimax tools; its contribution is their valid combination for this
grouped setting.

With overall failure probability \(\alpha\), simultaneous pairwise confidence
sequences bound context-specific risk differences while observed losses decide
which fixed within-stratum order advances. The resulting robust-regret bounds
hold for every candidate and every convex combination at every inspection.
Strategy weights may therefore be chosen from acquired losses without an
additional stochastic correction; at frame exhaustion, the bounds recover the
exact finite-frame targets. Specifically, we provide:
\begin{enumerate}
  \setlength{\itemsep}{0pt}
  \setlength{\parsep}{0pt}
  \setlength{\topsep}{2pt}
  \item a bounded representation of unequal grouped reveals and a
  library-relative robust-regret target over prespecified context mixtures;
  \item an anytime guarantee supporting certification of every retained
  candidate, one pure candidate, or an optimized randomized strategy; and
  \item a retrospective evaluation at \(\epsilon=.05\) comparing
  certification targets and acquisition paths on a leakage-conscious TE stress
  test and two RxRx1 cellular-imaging frames
  \citep{sypetkowski2023rxrx1}.
\end{enumerate}

Because selection rules can change which method appears preferable
\citep{gulrajani2021domainbed}, every comparison in the retrospective
\(\epsilon=.05\) evaluation holds the candidate libraries, predictions, data
partitions, dependency roots, context weights, and within-stratum orders fixed,
changing only the certification target or acquisition path. Across every TE and
RxRx1 order, certifying the optimized randomized strategy required fewer reveals
than certifying one pure model. However, frame-proportional or round-robin
acquisition was sometimes cheaper than the certificate-directed path, and
randomization did not consistently improve held-out risk. Enlarging the
permitted output from a single library vertex to a distribution therefore lowers
the cost of proving an expected-risk tolerance, rather than establishing a
universally better acquisition policy or predictive model.

\section{Related work}
\label{sec:related-work}

The relevant comparison is the sampling design, inferential target, and output,
not the application dataset. \citet{sawade2012active} and \citet{hara2024active}
use a fixed budget to compare or identify the lowest-average-loss model in a
test pool;
\citet{kossen2021active} estimate scalar test risk; and
\citet{karimi2021online} select pretrained classifiers from a data stream.
The closest anytime procedure constructs sequential model confidence sets
\citep{arnold2026sequential}. Among the cited methods, none combines exact unequal-weight risk on a
fixed frame, intact grouped acquisition without replacement, adaptive context
switching, worst-case context mixtures, and anytime robust-regret certification
for set-wide, fixed-model, and randomized outputs.

Hara et al. often identify a winner after tens of labels, and Kossen et al.
report roughly two- to four-fold improvements in effective labeling cost.
These gains are not directly comparable with A-HRMS frame use: their methods
query individual examples and target one winner or one risk estimate, whereas
A-HRMS preserves biological dependency roots and certifies worst-case risk
across contexts.

Active testing at large-language-model scale also queries individual task
examples \citep{berrada2025scaling}. A-HRMS instead lets dependencies determine
what must be revealed together while its policy chooses which stratum advances.
Prior methods therefore answer narrower or differently structured questions;
we do not claim that the biological tasks are intrinsically harder.

Minimax-regret optimization separates avoidable excess loss from loss no
available model can avoid \citep{agarwal2022mro}. Model confidence sets and
simultaneous comparisons with the best motivate a set-valued,
multiplicity-aware answer \citep{hansen2011mcs,hsu1981best}. A-HRMS uses
bounded without-replacement confidence sequences as its stochastic input
\citep{waudbysmith2020confidence}; it claims the grouped reduction and combined
guarantee, not a new confidence sequence, minimax-regret primitive, or
label-optimality theorem. Other work on target-performance estimation, temporal
shift, and source-mixture routing uses different information structures
\citep{chen2021mandoline,han2024model,dann2025routing}. Here, acquisition
reveals evaluation labels and never refits candidates. A coherent vector
confidence sequence could replace the pairwise layer without changing the
grouped estimand or certification targets.

\section{Problem formulation and A-HRMS}
\label{sec:method}

\paragraph{A two-model example.}
Suppose each microscopy well must be evaluated as a group. Across two cell
types A and B, Model~1 has full-frame Brier risks \((.10,.22)\) and Model~2 has
\((.22,.10)\). A context mixture says how much each cell type counts. With
equal central weights and \(\rho=.25\), A's allowed weight is \([.25,.75]\).
Robust regret is the largest excess mean Brier loss over the better library
model across these mixtures. Each fixed model can be \(.06\) worse, so neither
meets \(\epsilon=.05\), even after the full frame is revealed. Drawing either
model with probability \(.5\) instead has worst-case \emph{expected} regret
\(.03\). Each realized draw can still have regret \(.06\).

At an interim reveal, suppose the simultaneous bounds for Model~1 minus
Model~2 are \([-.16,-.08]\) in A and \([.08,.16]\) in B. The worst-case upper
certificate is \(.10\) for either fixed model but \(.05\) for the equal
randomized strategy. The rule stops for the randomized target because its
upper certificate is at most \(\epsilon\); it continues for either fixed
model. Each upper value follows by checking the two allowed endpoint mixtures.

\paragraph{Fixed finite evaluation frame.}
An evaluation item is either a genomic fragment in the TE study or a microscopy
site in RxRx1. In the binary setting, item \(i\) has a hidden label \(y_i\).
Each candidate model \(m\) has already assigned it a fixed probability
\(p_{im}\) (extended to multiclass outcomes in Appendix~\ref{app:rxrx1}).

Related items must sometimes be treated as a single statistical unit. We call
each predefined group of related items a \emph{dependency root}. Each item
belongs to exactly one root, so the roots partition the evaluation items. The
procedure reveals data in \emph{acquisition batches}, each of which contains
one or more complete roots. It never divides a root: acquiring a root reveals all of its
labels and all candidate-model losses together. A \emph{split block} serves a
different purpose. It prevents leakage when items are assigned to data
partitions and need not match a root or a batch.

Let \(\M=\{1,\ldots,M\}\) index the candidate models fixed before selection.
Let \(\E=\{1,\ldots,E\}\) index the TE families or cell types whose losses we
track separately; we call these the represented environments. The complete set
\(\mathcal R\) contains all available dependency roots. Together with the fixed
items, batches, environments, candidate library, predictions, and target
weights, it forms the finite evaluation frame. Only the labels and the losses
that depend on them remain hidden.
Inference is based on the fixed contributions of the roots, which need not be
independent or identically distributed. The roots remain intact during both
acquisition and analysis. Inferential probability is conditional on this fixed
frame and is taken over the loss-independent root permutations within strata
and any randomization in the acquisition policy. Policy randomization changes
only the predictable interleaving and not the simultaneous-coverage argument.

The signature \(s(r)\subseteq\E\) records which environments occur in root
\(r\). Let \(\mathcal S=\{s(r):r\in\mathcal R\}\) be the set of observed
signatures and \(\mathcal R_s=\{r\in\mathcal R:s(r)=s\}\) the corresponding
stratum, whose known size is \(N_s\). Once root \(r\) is revealed, we can calculate
\(\ell_{im}=(p_{im}-y_i)^2\in[0,1]\) for every item \(i\) and candidate
\(m\). This is the Brier loss. We use it because it rewards well-calibrated
probabilistic predictions and is strictly proper \citep{gneiting2007proper}.
It is also bounded in \([0,1]\), which allows the finite-sample concentration
bounds used by A-HRMS.

The analysis certifies a weighted risk on the fixed evaluation frame. Its
weights may reflect an eligible target population, or may give each dependency
root equal total weight within an environment. Generalization from a sampled
frame to the eligible population requires separate sampling assumptions.
For both cases, each item receives a positive target weight
\(\omega_{i,e}\) that is fixed without using evaluation outcomes. Let
\(I_{r,e}\) contain the items from environment \(e\) in root \(r\), let
\(W_{r,e}=\sum_{i\in I_{r,e}}\omega_{i,e}\), and let
\(c_{s,e}=\max_{r\in\mathcal R_s}W_{r,e}\). For \(s\in\mathcal S\),
\(r\in\mathcal R_s\), \(e\in s\), and a pair of candidates \((m,k)\), the
bounded contribution of root \(r\) is
\begin{equation}
 X_{r,e}^{mk}=\frac{1}{c_{s,e}}\sum_{i\in I_{r,e}}\omega_{i,e}
 (\ell_{im}-\ell_{ik})\in[-1,1].
 \label{eq:root-contribution}
\end{equation}
Let \(\mu_{s,e}^{mk}=N_s^{-1}\sum_{r\in\mathcal R_s}X_{r,e}^{mk}\) and
\(\beta_{s,e}=N_sc_{s,e}/\sum_{r\in\mathcal R:e\in s(r)}W_{r,e}\). The exact difference
between the two models' weighted Brier risks in environment \(e\) is then
\begin{equation}
 \Delta_e^{mk}=\sum_{s\in\mathcal S:e\in s}\beta_{s,e}\mu_{s,e}^{mk}.
 \label{eq:environment-contrast}
\end{equation}
Thus \(\Delta_e^{km}=-\Delta_e^{mk}\) and \(\Delta_e^{mm}=0\).
This normalization keeps each sequential contribution bounded without changing
the intended risk on the full frame. Appendix~\ref{app:extended-formulation}
describes the TE weights, the root-balanced sensitivity analysis, and the order
in which outcomes are unsealed.

\paragraph{Finite-frame mixture target.}
The importance assigned to each environment can affect which model looks best.
For \(d\geq1\), write
\(\Delta^d=\{a\in[0,1]^d:\sum_{j=1}^d a_j=1\}\) for the probability
simplex.
For \(q\in\Delta^E\), let \(q_e\) be the weight given to environment \(e\)'s
finite-frame risk. Before model selection, we fix a strictly positive central
mixture \(\pi\in\Delta^E\) and the following chi-squared ambiguity set:
\begin{equation}
 \Q=\left\{q\in\Delta^E:
 \sum_{e=1}^E\frac{(q_e-\pi_e)^2}{\pi_e}\leq\rho\right\},
 \qquad \rho=.25.
 \label{eq:ambiguity}
\end{equation}
In the TE analysis, \(\pi_e\) equals the proportion of the complete,
label-blind eligible TE population that belongs to family \(e\). We fix this
mixture before accessing labels indicating overlap with candidate
cis-regulatory elements (cCREs) or candidate losses. A
uniform mixture across TE families is included as a prespecified sensitivity
analysis, not as a reweighting chosen after seeing the results.

The set \(\Q\) allows the environment weights to vary around their central
values because their relative importance is uncertain. These weights only
recombine risks from the frozen evaluation frame. They do not describe the
distribution of future observations.

Following the library-relative minimax-regret principle
\citep{agarwal2022mro}, the finite-frame robust regret of candidate model
\(m\) is
\begin{equation}
 \Gamma_m=\max_{q\in\Q}\max_{k\in\M}
 \sum_e q_e\Delta_e^{mk}.
 \label{eq:robust-regret}
\end{equation}
This quantity asks how far a fixed candidate could fall behind the best model
under the least favorable allowed mixture. We select models that minimize
\(\Gamma_m\), giving the target \(\argmin_{m\in\M}\Gamma_m\). The certificate
applies to any fixed, nonempty, compact set
\(\Q\subseteq\Delta^E\). Because each candidate is also compared with itself,
\(\Gamma_m\) cannot be negative.

For randomized selection, let \(w\in\Delta^M\) assign probability \(w_m\) to
candidate \(m\). The procedure draws one candidate according to \(w\); it does
not average their predicted probabilities. The robust regret of its expected
loss is
\begin{equation}
 \Gamma_{\mathrm{mix}}(w)=
 \max_{q\in\Q}\max_{k\in\M}\sum_m w_m\sum_e q_e\Delta_e^{mk},
 \qquad
 w^\star\in\argmin_{w\in\Delta^M}\Gamma_{\mathrm{mix}}(w).
 \label{eq:mixed-regret}
\end{equation}
The simplex contains every pure candidate as a vertex, so the optimized
mixture cannot have larger full-frame robust regret than the best pure model.
The guarantee concerns expected loss under randomized deployment of one fixed
candidate, not the loss of an ensemble or a guarantee for every realized draw.
The context mixture and comparator are chosen against the distribution \(w\),
not after the candidate has been drawn; Equation~\eqref{eq:mixed-regret} is
therefore generally different from \(\sum_m w_m\Gamma_m\).

The condition \(\Gamma_m\leq\epsilon\) has a direct interpretation: under
every allowed mixture in \(\Q\), model \(m\)'s weighted Brier risk is within
\(\epsilon\) of the best model in the frozen library. This is worst-case excess
loss relative to that library. It is not worst-case absolute loss or online
cumulative regret, and it does not cover a biological context missing from the
evaluation frame.

\paragraph{Choosing \(\rho\) and \(\epsilon\).}
The radius \(\rho\) limits changes in the \emph{joint} vector of context
weights. Given plausible cohort or assay mixtures \(q^{(j)}\) specified before
evaluation outcomes are inspected, one can choose a radius at least
\(\max_j\sum_e(q_e^{(j)}-\pi_e)^2/\pi_e\). For orientation, each individual
weight satisfies \(|q_e-\pi_e|\leq\sqrt{\rho\pi_e(1-\pi_e)}\): at
\(\rho=.25\), a balanced two-context mixture permits A to range from \(.25\)
to \(.75\), while one of eight uniform weights can reach about \(.290\).
These are \emph{marginal} bounds; context weights must still sum to one and
their individual extrema need not be jointly attainable. The tolerance
\(\epsilon\) is the maximum acceptable mean Brier-risk excess over the best
model in the frozen library under every allowed mixture. It should be chosen
before selection outcomes from an application-specific acceptable mean loss
gap, optionally informed by an independent baseline, with certification cost
reported across declared tolerances. It is neither an absolute-error bound nor
a calibration or utility guarantee (Appendix~\ref{app:sensitivity}). In these
retrospective evaluations, \(\rho=.25\) is retained from the earlier TE protocol,
while \(\epsilon=.05\) and randomized output are uncalibrated operating choices
rather than biologically elicited utility thresholds.

\paragraph{Guarantee and acquisition policy.}

A-HRMS separates three objects. The statistical certificate determines what
may be claimed with simultaneous validity. The acquisition path determines
which eligible stratum and root batch is revealed next. The certification target
determines which action must satisfy the robust-regret tolerance. Improving one
does not automatically improve the others. Using the roots revealed so far,
the inference component updates the pure and mixed robust-regret bounds and the
pure-model confidence set. It certifies the chosen target or continues
until the frame is exhausted.
Theorem~\ref{thm:anytime} remains valid for any allowed acquisition policy that
uses only information already revealed. The acquisition component separately
chooses the next eligible batch.

Appendix~\ref{app:algorithm} defines one acquisition policy whose score combines
the current confidence-sequence width with the estimated relevance of a batch
to the decision. We do not claim that this policy minimizes the number of
labels. Its limited empirical savings restrict what we can conclude about the
policy, but they do not alter the statistical certificate. Figures and tables
use ``A-HRMS'' as shorthand for this certificate-directed policy. Every policy
we compare uses the same certificate.

At acquisition time \(t\), A-HRMS has simultaneous bounds on the weighted
Brier-loss difference between every pair of candidate models in each
represented environment:
\(\underline{\Delta}_e^{mk}(t)\leq\Delta_e^{mk}\leq
\overline{\Delta}_e^{mk}(t)\). Bounds are constructed for \(m<k\); we set
\(\underline\Delta_e^{km}(t)=-\overline\Delta_e^{mk}(t)\),
\(\overline\Delta_e^{km}(t)=-\underline\Delta_e^{mk}(t)\), and
\(\underline\Delta_e^{mm}(t)=\overline\Delta_e^{mm}(t)=0\).
The method imposes exact antisymmetry and carries these bounds through the
robust-regret calculation in Equation~\eqref{eq:robust-regret}:
\begin{equation}
 \RRlo_m(t)=\max_{q\in\Q}\max_{k\in\M}\sum_e q_e\underline{\Delta}_e^{mk}(t),
 \qquad
 \RRhi_m(t)=\max_{q\in\Q}\max_{k\in\M}\sum_e q_e\overline{\Delta}_e^{mk}(t).
 \label{eq:regret-bounds}
\end{equation}
For each of the \(\binom{M}{2}\) unordered model pairs, the procedure
calibrates every stratum--environment coordinate separately and then imposes
exact antisymmetry. It does not use deterministic relationships among three or
more model comparisons, such as
\(\Delta_e^{mk}+\Delta_e^{kj}=\Delta_e^{mj}\), to narrow the intervals.
Ignoring these relationships does not weaken validity, but it can make the
bounds more conservative than a coherent joint-risk analysis.

The optimized mixed upper certificate is
\begin{equation}
 \RRhi_{\mathrm{mix}}(t)=
 \min_{w\in\Delta^M}\max_{q\in\Q}\max_{k\in\M}
 \sum_m w_m\sum_e q_e\overline{\Delta}_e^{mk}(t).
 \label{eq:mixed-upper}
\end{equation}
We solve this convex minimax problem by deterministic constraint generation.
The ideal certificate in Equation~\eqref{eq:mixed-upper} uses the exact
minimum. Numerically, constraint generation returns a feasible
\(\widehat w(t)\). Its feasible-strategy upper value is
\[
 \widetilde U_{\mathrm{mix}}(t)=
 \max_{q\in\Q}\max_{k\in\M}\sum_m\widehat w_m(t)
 \sum_e q_e\overline\Delta_e^{mk}(t)
 \geq\RRhi_{\mathrm{mix}}(t).
\]
We accept the solution only when its separately evaluated upper-minus-lower
gap is at most \(10^{-7}\), and use \(\widetilde U_{\mathrm{mix}}(t)\) for
empirical stopping. The implementation compares the feasible upper
value with \(\epsilon+10^{-12}\); the literal computational threshold is
therefore \(\epsilon+10^{-12}\), subject also to solver precision. Optimization
suboptimality can delay stopping without altering simultaneous coverage, which
holds across all \(w\), including data-dependent choices.

The procedure reports both one default model and a model confidence set:
\begin{equation}
 \widehat m(t)\in\argmin_{m\in\M}\RRhi_m(t),
 \qquad
 \C(t)=\{m\in\M:\RRlo_m(t)\leq\min_{j\in\M}\RRhi_j(t)\}.
 \label{eq:decision}
\end{equation}
A candidate leaves \(\C(t)\) only when its lower robust-regret bound exceeds
another model's upper bound. Retention indicates non-exclusion rather than
equivalence or a complete ranking, and \(\widehat m(t)\) is a deterministic
representative recalculated at batch boundaries (tie rules in
Appendix~\ref{app:algorithm}). Certifying every member of \(\C(t)\) protects a
downstream choice among retained models based on secondary criteria such as
compute cost or interpretability while preserving the \(\epsilon\)-guarantee on
the frozen frame, whereas certifying \(\widehat m(t)\) protects only that
representative; our experiments do not test whether a downstream choice changes
biological conclusions.

For each root stratum \(s\), each environment \(e\) represented in that
stratum, and each candidate pair \((m,k)\) with \(m<k\), A-HRMS maintains a
two-sided confidence sequence for the finite-frame mean
\(\mu_{s,e}^{mk}\). This gives
\(K=\sum_{s\in\mathcal S}|s|\binom{M}{2}\) fixed coordinates. We use the conventional overall
failure probability \(\alpha=.05\), although this value is not scientifically
unique. Before acquisition, we assign \(\alpha/K\) to each coordinate and
divide that probability equally between its two tails. Each confidence
sequence accounts for repeated inspection over time. We construct the bounds
by inverting the empirical-Bernstein test supermartingale for sampling without
replacement \citep{serfling1974probability,waudbysmith2020confidence}, then
intersect them with the deterministic range allowed by the roots not yet
revealed.

Before any label or model loss is accessed, we draw a uniformly randomized
order of the dependency roots within each stratum. A stratum's confidence
sequence advances only along its fixed order. The procedure may nevertheless
choose which stratum to advance next using all labels and losses revealed so
far. If
\([\underline{\mu}_{s,e}^{mk}(t),
\overline{\mu}_{s,e}^{mk}(t)]\) is the coordinate sequence after global step
\(t\), the corresponding environment-level bounds are
\begin{equation}
 \underline{\Delta}_e^{mk}(t)=\sum_{s\in\mathcal S:e\in s}\beta_{s,e}
 \underline{\mu}_{s,e}^{mk}(t),\qquad
 \overline{\Delta}_e^{mk}(t)=\sum_{s\in\mathcal S:e\in s}\beta_{s,e}
 \overline{\mu}_{s,e}^{mk}(t).
 \label{eq:aggregate-cs}
\end{equation}
Each aggregate interval is then intersected with \([-1,1]\), the deterministic
range of an environment-level Brier-risk difference. These are design-based
bounds for fixed, bounded root contributions. Combining
consecutive roots into a batch changes only how often the procedure can inspect
the bounds and decide whether to stop.

After each complete batch, A-HRMS evaluates three nested certification targets:
\begin{equation}
\begin{aligned}
 U_{\mathrm{set}}(t)&=\max_{m\in\C(t)}\RRhi_m(t),&
 U_{\mathrm{pure}}(t)&=\min_m\RRhi_m(t),&
 U_{\mathrm{mix}}(t)&=\RRhi_{\mathrm{mix}}(t).
\end{aligned}
\label{eq:stopping}
\end{equation}
In the ideal rule, a target is certified once its upper value is at most
\(\epsilon\). The empirical mixed replay uses the feasible value
\(\widetilde U_{\mathrm{mix}}(t)\) and the disclosed numerical threshold
\(\epsilon+10^{-12}\). These targets
serve different decisions. Set-wide certification (\(U_{\mathrm{set}}\))
allows later choice among retained models; pure certification
(\(U_{\mathrm{pure}}\)) supports one fixed deployed model and a guarantee on
that candidate. Mixed certification (\(U_{\mathrm{mix}}\)) supports a
randomized model draw only where expected risk is the relevant criterion. A
deployment must declare whether one draw is made per item, screening batch,
or entire deployment, and log its realized draws; the replay does not
establish which unit would be appropriate in practice. Linearity gives the
stated expected finite-frame risk for a draw independent of evaluation
outcomes, but neither a realized draw nor a finite batch of draws is
guaranteed to satisfy \(\epsilon\). A fixed model is required when a
per-model guarantee is needed. Along any shared path, ideal stopping times
satisfy \(T_{\mathrm{mix}}\leq T_{\mathrm{pure}}\leq T_{\mathrm{set}}\) because
pure models are vertices of \(\Delta^M\) and \(\widehat m(t)\in\C(t)\);
numerical suboptimality alone can only delay empirical mixed stopping, and targets not
crossing \(\epsilon\) by full reveal are marked exhausted.

The \(\epsilon=.05\) evaluation considers all three targets along six shared
acquisition paths and adds mixture-directed versions of the
certificate-directed and worst-context paths. Appendix~\ref{app:algorithm}
gives the evaluation loop, numerical optimizer, tie rules, policy definitions,
and cost accounting.

\section{Validity}
\label{sec:validity}
\label{sec:theory}

Each confidence-sequence coordinate follows one mean Brier-loss difference for
a particular pair of models, root stratum, and environment. Under the ordering
conditions above, the Bonferroni allocation and the without-replacement
supermartingale give a simultaneous guarantee: with probability at least
\(1-\alpha\), every coordinate covers its finite-frame mean at every local
reveal count and hence at every global acquisition time. Denote this event by
\(\mathcal G\).

\begin{lemma}
\label{lem:interleaving}
Suppose the confidence sequence for coordinate \(j\) covers its fixed
finite-frame mean at every local reveal count, with error probability
\(\alpha_j\). A predictable rule may interleave the fixed coordinate orders in
any way. All resulting intervals then cover at every global acquisition time
with probability at least \(1-\sum_j\alpha_j\).
\end{lemma}

\begin{theorem}
\label{thm:anytime}
On event \(\mathcal G\), for every acquisition time \(t\), let
\(w_U^\star(t)\) minimize Equation~\eqref{eq:mixed-upper}. Then, for every
candidate \(m\),
\(\RRlo_m(t)\leq\Gamma_m\leq\RRhi_m(t)\). Every
\(m^\star\in\argmin_{j\in\M}\Gamma_j\) belongs to \(\C(t)\), and
\(\widehat m(t)\in\C(t)\). If
\(U_{\mathrm{set}}(t)\leq\epsilon\), every \(m\in\C(t)\) satisfies
\(\Gamma_m\leq\epsilon\); if \(U_{\mathrm{pure}}(t)\leq\epsilon\), the
selected candidate satisfies \(\Gamma_{\widehat m(t)}\leq\epsilon\); and if
\(U_{\mathrm{mix}}(t)\leq\epsilon\), then
\(\Gamma_{\mathrm{mix}}(w_U^\star(t))\leq\epsilon\). For the feasible
numerical strategy \(\widehat w(t)\),
\(\widetilde U_{\mathrm{mix}}(t)\leq\epsilon\) implies
\(\Gamma_{\mathrm{mix}}(\widehat w(t))\leq\epsilon\). At complete-frame
exhaustion at time \(T\),
\(U_{\mathrm{set}}(T)=U_{\mathrm{pure}}(T)=\min_m\Gamma_m\) and
\(U_{\mathrm{mix}}(T)=\min_{w\in\Delta^M}\Gamma_{\mathrm{mix}}(w)\).
\end{theorem}

The certificate is demanding because validity must survive repeated inspection
over time, many paired model comparisons, unequal grouped contributions,
adaptive switching among contexts, and maximization over both competing models
and allowed context mixtures. Unlike a fixed-budget procedure that reports the
current empirical winner, A-HRMS must remain valid at every inspected
acquisition boundary. Lemma~\ref{lem:interleaving} preserves local confidence
sequences under predictable interleaving. Fixed nonnegative aggregation then
reconstructs context-specific risks, and maximizing the covered loss differences
produces the robust-regret bounds.

Event \(\mathcal G\) covers every candidate comparison simultaneously and
therefore every convex combination of those comparisons. Strategy weights may consequently be
optimized after observing acquired losses without a separate stochastic
correction. At complete-frame exhaustion, the procedure recovers exact
finite-frame targets rather than an asymptotic approximation. Crucially, Theorem~\ref{thm:anytime} is conditional on the fixed library and
frame, intact roots, bounded paired contributions, prespecified weights,
batches, contexts, and ambiguity set, and loss-independent within-stratum root
orders. It certifies finite-frame selection under these design assumptions and
cannot detect omitted superior models, mislabeled items, train--evaluation
leakage, misspecified roots or contexts, or transfer failure to a new
population. Appendices~\ref{app:algorithm}, \ref{app:theory-details},
\ref{app:numerical}, and \ref{app:reproducibility} detail the algorithm, proofs,
simulations, and assumptions.
Across 5,700 generated frames, all 102,600 policy-by-certification-target
combinations attained their targets and maintained observed anytime simultaneous
coverage (Appendix~\ref{app:numerical}).

\section{Empirical results: randomized output lowers certification cost}
\label{sec:te}

The empirical results below evaluate randomized output retrospectively at
\(\epsilon=.05\) under identical candidate
libraries, frames, predictions, dependency roots, partitions, context weights,
and root orders; each comparison varies only the certification target or
acquisition path under fixed simultaneous bounds. The randomized strategy draws
one candidate using its optimized weights rather than averaging predictions,
certifying expected robust regret without requiring every positive-weight
candidate to meet \(\epsilon\) individually. Code is available at
\url{https://github.com/daa46/hrms}.

\begin{figure}[t]
  \centering
  \includegraphics[width=.99\linewidth]{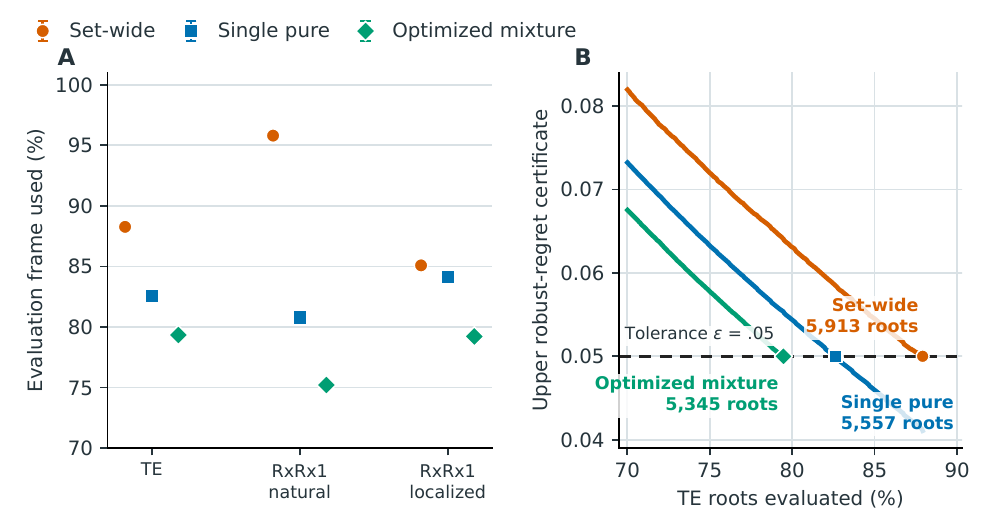}
  \caption{\textbf{Randomized output certified earlier in two biological
  replays.} A: mean frame use at \(\epsilon=.05\); error bars are normal 95\%
  Monte Carlo intervals. B: upper certificates in the canonical
  transposable-element (TE) order, zoomed to the final 30\% of roots; endpoints
  mark certification. Every TE confidence set retained all 24 candidates.}
  \label{fig:mixed-contracts}
\end{figure}

\paragraph{TE-derived grouped-evaluation stress test.}
The TE application illustrates why grouping is not merely an abstract
statistical complication. Sequence identity, genomic overlap, and approximate
homology make unrestricted item-level acquisition or random splitting
scientifically questionable. Exact sequence and coordinate relationships define
dependency roots. Approximate homology is evaluated across all four sequence
views using fixed 80\% identity and 80\% bidirectional-coverage thresholds; no
dependency or homology edge may cross a partition. We construct the cohort and
sequence views without using outcomes. Training, calibration, selection, test,
and untouched audit data remain separate throughout. Predictions are fixed
before the corresponding outcomes are opened, and bootstrap and permutation
procedures preserve roots.

The genomic contribution is therefore a leakage-conscious stress test of
grouped evaluation rather than a claim of state-of-the-art sequence
prediction. Its 24 candidates are simple character \(k\)-mer logistic,
stochastic-gradient-descent logistic, and complement-naive-Bayes models. Brier
risk is standardized to a fixed mixture of eight TE families. The rigor lies
primarily in the construction of the finite frame and control of sequence,
coordinate, and outcome leakage. These controls do not prove biological
independence. Appendix~\ref{app:te-data} gives the construction and full
assumption boundary.

At \(\epsilon=.05\), set-wide, single-pure, and optimized-mixture
certification used 88.27\%, 82.59\%, and 79.34\% of roots on average. The
mixture saved 218.8 roots and 54.7 batches relative to single-pure
certification, with positive savings in all 20 orders. Canonical crossings
occurred after 5,913, 5,557, and 5,345 roots. The mixture assigned positive
weight to 14 candidates, while the pure confidence set retained all 24. A
mixture-directed path used 79.31\%, whereas frame-proportional acquisition was
cheaper at 76.26\%. Enlarging the action from a library vertex to a
distribution therefore moved the stopping boundary earlier, but the gain
comes from the certification target rather than universal superiority of the
certificate-directed path.

Test-frame robust regrets were .00205 (mixture) and .00136 (pure), difference
.00069 (95\% root-bootstrap interval \([-.00005,.00157]\)). Untouched-audit
regrets were .01557 and .02239, difference \(-.00682\)
(\([-.00845,-.00543]\)). All met \(\epsilon=.05\), though randomized selection
slightly increased regret on test while reducing it on audit; earlier
certification thus does not consistently improve held-out risk, and a selection
certificate does not transfer to another frame.

\paragraph{RxRx1 computational replay.}
Imaging sites are nested within wells, making a well rather than an arbitrary
site the dependency root, while cell types define heterogeneous contexts. The TE and RxRx1 frames
therefore instantiate grouping through different biological mechanisms:
sequence relatedness and experimental nesting.

Using frozen predictions, all three certification targets were met in all 200 orders for both
RxRx1 libraries. In the natural library, set-wide, single-pure, and
optimized-mixture certification used 95.80\%, 80.78\%, and 75.21\% of wells.
The localized-library values were 85.09\%, 84.14\%, and 79.22\%. Mixtures
saved 60.2 and 53.1 wells relative to single-pure certification, with positive
savings in every order. Round-robin acquisition remained cheaper, at 72.58\%
and 75.53\%. On untouched audit, both mixtures satisfied \(\epsilon=.05\),
but the selected pure candidates had lower robust regret. This again isolates
a gain from changing the certification target rather than an acquisition-policy or predictive-risk
improvement (design and libraries in Appendix~\ref{app:rxrx1}).

\section{Limitations and conclusion}
\label{sec:limitations}

A-HRMS certifies three outputs from a fixed library: every retained model, one
fixed model, or a randomized strategy whose guarantee governs expected Brier
risk under a single model draw rather than prediction averaging or every draw.
A fixed model remains necessary whenever workflows require deterministic
reproducibility or a per-model guarantee. Across all tested TE and RxRx1
acquisition orders, randomized certification used fewer reveals than single-pure
certification, whereas held-out risk did not consistently improve and simpler
acquisition rules were sometimes cheaper; earlier stopping thus reflects a less
demanding output target rather than a better acquisition rule or predictor.

Because validity applies only to the frozen library and frame with prespecified
intact roots, weights, contexts, ambiguity set, tolerance, batches, and
within-stratum orders, the certificate cannot detect omitted models, label
errors, leakage, misspecified groups or contexts, or population shift, nor does
non-exclusion imply equivalence. Under uncalibrated operating values
(\(\epsilon=.05\), \(\rho=.25\)), reveal counts conflate confidence-sequence
width, pairwise bounds, multiplicity, separability, tolerance, target choice,
and acquisition order; coherent multi-model bounds might reduce cost.

\clearpage
\begin{ack}
This research received no specific external funding.
The authors declare no competing financial interests.
\end{ack}

\bibliographystyle{plainnat}
\bibliography{references}

\clearpage
\appendix

\section{TE data, candidate library, and frozen evaluation design}
\label{app:te-data}

\subsection{Pinned inputs and software}

All inputs use Genome Reference Consortium Human Build 38 (GRCh38; hg38 at
UCSC; GenBank assembly accession GCA\_000001405.15 \citep{ncbi2026genbank}). We
pinned the exact input
files by SHA-256 checksum on 26 August 2026. The cohort-construction inputs
consist of public genome annotations and reference sequence; no individual-level
genotype or phenotype records were used. Table~\ref{tab:te-inputs} lists each
provider file, version, role, access stage, and SHA-256 checksum. It also
distinguishes the three inputs available to the prelabel pipeline from the
ENCODE SCREEN Registry V4 cCRE file, which the cohort-construction pipeline did
not access until after the cohort and sequence views had been frozen.

\begin{table}[ht]
  \centering
  \caption{Pinned primary inputs. Checksums are SHA-256.}
  \label{tab:te-inputs}
  \small
  \setlength{\tabcolsep}{3pt}
  \begin{tabular}{@{}>{\raggedright\arraybackslash}p{.24\linewidth}>{\raggedright\arraybackslash}p{.16\linewidth}>{\raggedright\arraybackslash}p{.26\linewidth}>{\raggedright\arraybackslash}p{.29\linewidth}@{}}
    \toprule
    Provider and exact file & Version & Role and access stage & SHA-256 \\
    \midrule
    UCSC Repeat Browser
    \href{https://hgdownload.soe.ucsc.edu/hubs/RepeatBrowser2020/hg38/hg38_2020_rmsk.bed}{\texttt{hg38\_2020\_rmsk.bed}}
    \citep{fernandes2020repeatbrowser}
    & 2020 hg38 hub
    & Fragment coordinates and names; prelabel eligibility
    & {\tiny\ttfamily e0b8f6c70766c15d418e6933f610b8c\newline
      1497cb62b46f3d1efaa56b4b80c171f2a} \\
    \addlinespace
    UCSC Genome Browser
    {\footnotesize\href{https://hgdownload.soe.ucsc.edu/goldenPath/hg38/database/rmskOutCurrent.txt.gz}{\texttt{rmskOutCurrent.txt.gz}}}
    \citep{casper2026ucsc}
    & hg38 rolling snapshot, pinned by hash
    & RepeatMasker class/family mapping; prelabel eligibility
    & {\tiny\ttfamily 3c940b46b1074698386e4cb6ff50c7ac\newline
      2bdb1dd5c6669a6ea57c9ae7798810dc} \\
    \addlinespace
    UCSC Genome Browser
    \href{https://hgdownload.soe.ucsc.edu/goldenPath/hg38/bigZips/hg38.2bit}{\texttt{hg38.2bit}}
    \citep{casper2026ucsc,schneider2017grch38}
    & \scriptsize GRCh38\newline GCA\_000001405.15
    & Sequence extraction and reference-allele checks; prelabel
    & {\tiny\ttfamily 1f67aaa17a77b327738fe750ab37430a8\newline
      5dddf73c7d9189385ad1839259acec0} \\
    \addlinespace
    ENCODE SCREEN
    \href{https://downloads.wenglab.org/Registry-V4/GRCh38-cCREs.bed}{\texttt{GRCh38-cCREs.bed}}
    \citep{moore2026registry}
    & Registry V4
    & cCRE annotation-overlap labels, opened only after the prelabel freeze
    & {\tiny\ttfamily a292aea64edea7efbef275140b78116e\newline
      fdef1bea5b729dc9e5513421dc868dda} \\
    \bottomrule
  \end{tabular}
\end{table}

ENCODE permits unrestricted reuse of its released data and requests citation
of the relevant Consortium publications, data producers, and accessions
\citep{encode2026datause}. UCSC requests appropriate credit, and any applicable
terms or restrictions imposed by underlying data providers remain in force
\citep{ucsc2026conditions}. We extracted sequences with UCSC
\texttt{twoBitToFa} v369 and searched for homology with Many-against-Many
sequence searching 2 (MMseqs2), release 18-8cc5c, commit
\texttt{8cc5ce367b5638c4306c2d7cfc652dd099a4643f}, distributed under the
Massachusetts Institute of Technology (MIT) License
\citep{steinegger2017mmseqs2,mmseqs22025software}.

\subsection{Cohort construction, sequence views, and annotation-overlap label}

Each observation is an annotated Repeat Browser fragment rather than a
reconstructed insertion. The classifiers receive four versions of its
sequence: the full oriented fragment and fixed 128-, 256-, and 512-base-pair
(bp) windows around its midpoint. Several other units have distinct roles. The
fragment is the observation, the sequence view is the classifier input, the
dependency root is the indivisible reveal unit used by the sequential analysis,
and the split block keeps fragments linked by the prespecified leakage rules
within the same partition. A batch reveals up to four consecutive roots in the
fixed within-stratum order and all 24 paired candidate losses for their
constituent fragments.

The pipeline first maps each Repeat Browser name to its most common RepeatMasker
class and family annotation, resolving count ties lexicographically. It then
retains zero-based, half-open records on chromosomes 1--22 and X that have a
valid strand, are at least 100 bp long, and belong to one of eight prespecified
families: Alu, ERV1, ERVL, ERVL-MaLR, L1, L2, MIR, or hAT-Charlie.

The midpoint anchor is
\(\lfloor(\mathrm{start}+\mathrm{end})/2\rfloor\) and depends only on the
fragment coordinates. The pipeline constructs half-open windows of 128, 256,
and 512 bp around this anchor. A fragment is removed before sampling if any
required window would extend beyond the chromosome boundary.

We select at most 6,000 fragments from each prespecified family using the
smallest SHA-256 priorities of the source-row identifiers under the fixed seed
\texttt{hrms-outcome-blind-te-v1}. Under this uniform hash-priority sampling
design, the nominal inclusion probability for a coordinate-eligible fragment
in family \(e\), containing \(N_e\) eligible fragments, is
\(\min(6000,N_e)/N_e\); we record its inverse as the sampling weight. Only after
the coordinate sample has been selected does the pipeline extract the full
fragment and three fixed windows from hg38. Each sequence is oriented 5-prime
to 3-prime relative to the annotated fragment strand. A selected fragment is
rejected if any sequence view is incomplete or contains more than 1\% ambiguous
bases.

The coordinate-eligible frame contained 3,771,344 fragments across the eight TE
families, with family sizes ranging from 146,258 to 1,131,209. Because every
family exceeded the cap, each contributed exactly 6,000 sampled fragments. No
sampled fragment failed sequence quality control, so the post-sampling
quality-control step did not alter the selected cohort or its sampling weights.
The resulting frozen cohort therefore contained 48,000 fragments, balanced by
family. Before intersecting the cohort with cCRE annotations, we fixed its
coordinates, retained fragments, four sequence views, configuration, and source
hashes.

\label{app:strict-negative}

After this prelabel freeze, a fragment receives cCRE annotation-overlap label
one if any proximal or distal enhancer-like cCRE satisfies
\[
\frac{|\mathrm{fragment}\cap\mathrm{cCRE}|}
      {|\mathrm{cCRE}|}\geq.5.
\]
Thus, the criterion requires the fragment to overlap at least half of the
qualifying cCRE; it does not require reciprocal 50\% coverage of the fragment.
If several cCREs qualify, the pipeline chooses among them in the following
order: largest overlap fraction, largest number of overlapping bases, earliest
start, earliest end, and finally the configured cCRE-class order. Every sampled
fragment that fails this rule receives a negative annotation-overlap label.
Because labels are assigned only after the cohort is frozen and no
outcome-dependent filtering is applied, post-label selection does not alter the
realized label prevalence of the sampled cohort. A negative label means only
that the fragment did not meet the fixed annotation rule; it does not establish
biological inactivity or lack of regulatory function \citep{moore2026registry}.

The stricter negative diagnostic also examines the surrounding sequence. Let
\(U_i\) be the smallest genomic interval containing the annotated fragment and
all three fixed midpoint windows. We extend \(U_i\) by 256 bp on both sides and
clip the resulting interval to the chromosome bounds. A fragment is called
strict-negative only if this entire interval intersects no Registry V4 cCRE of
any class.

\subsection{Leakage graph across all views and four-way split}

For each of the four sequence views, we choose the lexicographically smaller of
the oriented sequence and its reverse complement as the canonical form. Within
each view, we connect fragments whose canonical sequences are exact duplicates
and fragments whose corresponding half-open genomic intervals overlap. The
connected components induced by the union of these exact-sequence and
coordinate relationships define the dependency roots.

We then search for approximate homology separately within each predefined
sequence view using the pinned MMseqs2 command, with both strands searched,
minimum sequence identity of .80, and minimum coverage of .80 for both query
and target \citep{mmseqs22025software}. Each sharded search uses 4,000 queries,
8,000 targets, eight threads, and explicit output limits that abort rather than
truncate the search. Specifically, a job aborts if it would exceed 12 million
reported matches or 512~MiB of raw output, with additional limits of 3~GiB per
sequence view and 12~GiB across all four views. MMseqs2 \texttt{--max-seqs} is
set to the complete target-shard size, so these safeguards impose no additional
match filter: a completed search can return every match satisfying the
prespecified identity and coverage criteria within that query--target shard.
Raw matches are reduced to the edges needed to define connected components. We
validate a spanning forest for the resulting components within each view before
adding the detected approximate-homology edges to the exact dependency graph.
The resulting larger connected components define the split blocks.

The splitting algorithm receives only identifiers, environments, coordinates,
sequences, and graph edges; it cannot access outcome columns or label paths. A
single seed-42 stream from NumPy's 64-bit Permuted Congruential Generator
(PCG64) supplies two permutations for each of eight starting points: one orders
the split blocks and the other prioritizes the partitions. The algorithm first
places blocks with the most concentrated support. The trial-specific block
permutation resolves concentration ties, and the partition-priority permutation
resolves equal placement scores.

The algorithm assigns complete split blocks while approaching target
proportions of 60\% training, 15\% selection, 15\% test, and 10\% audit. Its objective balances
overall and family-specific counts of both fragments and roots, giving the root
count terms twice the weight. Every nontraining partition must contain at least
100 roots from every family. Among feasible trials, the assignment with the
smallest objective is selected. Exact objective ties are resolved first by the
assignment bytes and then by the block permutation. No dependency edge or
approximate-homology edge identified under these prespecified rules may cross a
partition boundary. Table~\ref{tab:te-split} reports the resulting split and
the effect of its largest connected block.

\begin{table}[ht]
  \centering
  \caption{Four-way outcome-blind split by fragments, dependency roots, and
  split blocks (largest block measured in fragments).}
  \label{tab:te-split}
  \small
  \begin{tabular}{@{}lrrrr@{}}
\toprule
Partition & Fragments & Dependency roots & Split blocks & Largest block \\
\midrule
Training & 29,798 & 29,477 & 22,474 & 6,818 \\
Selection & 6,769 & 6,726 & 6,015 & 71 \\
Test & 6,768 & 6,729 & 5,976 & 154 \\
Audit & 4,665 & 4,628 & 2,716 & 748 \\
\bottomrule
\end{tabular}

\end{table}

\subsection{Frozen sequence-classifier library}
\label{app:te-details}

The fixed library contains 24 candidates formed by combining three learner
grids with four sequence views: the 128-, 256-, and 512-bp midpoint windows and
the full oriented fragment. Sixteen candidates use logistic regression on
character \(k\)-mers with \(k\in\{4,6\}\) and inverse regularization strength
\(C\in\{.1,1\}\). Four use stochastic-gradient-descent
(SGD) logistic regression with \(k=5\) and regularization parameter
\(10^{-4}\). The remaining four use complement naive Bayes with \(k=5\) and
additive smoothing parameter .5. Every fit uses seed 42. We fixed this configuration before
opening any selection, test, or audit outcome.

This deliberately simple library is a controlled vehicle for evaluating the
statistical procedure, not a state-of-the-art genomic predictor. Regulatory
sequence models such as DeepSEA, Enformer, and Sei operate at a substantially
different level of predictive complexity
\citep{zhou2015deepsea,avsec2021enformer,chen2022sei}. DeepTE and TERL instead
perform TE taxonomic classification, so their accuracy or F1 scores are not
comparable with Brier loss for the cCRE-overlap task
\citep{yan2020deepte,cruz2021terl}. Some TE classifiers explicitly address
exact duplicate contamination; the present design additionally blocks
approximate homology and coordinate relationships across all four sequence
views. Accordingly, this replay is not a biological discovery study comparable
with large regulatory-TE analyses such as \citet{du2024regulatory}.

All candidates use uppercase, \(\ell_2\)-normalized TF--IDF character features
with document-frequency filtering and shared vectorizers for compatible
candidates. Shared feature construction is counted once in the cost analysis.

Before opening selection labels, we also compare the candidate prediction
vectors. Two vectors are exact duplicates if their float64 bytes match in the
canonical fragment order. They are near duplicates if their maximum absolute
difference is no greater than \(10^{-6}\) or their Pearson correlation is at
least .999999. This check reports similarity only; it does not use losses or
alter the fixed library.

Logistic regression uses liblinear; SGD uses averaged log-loss updates. Both
use \(\ell_2\) regularization and normalized inverse sampling weights. Analyses
used Python 3.12.7, NumPy 2.5.2, pandas 3.0.5, and scikit-learn 1.9.0.

Training roots are split approximately 85/15 into whole-root fitting and
calibration subsets balanced across family-by-label cells. Vectorizers and
classifiers use only the fitting subset, and Platt calibration uses only the
calibration subset. Selection, test, and audit labels are accessed only at
their corresponding stages.

\subsection{Family and subfamily support}

All eight prespecified families remain represented environments; we never
exclude a family because of its positive or negative label counts. We
prespecified the subfamilies from label-free selection metadata before opening
selection outcomes. To support the primary family- or subfamily-level ranking
analysis, a subfamily must contain at least 50 dependency roots and 20 split
blocks in the selection partition, with maximum inverse-probability root
leverage no greater than .05. We apply the same criteria separately in the test
and audit partitions. A cell used only for descriptive reporting may instead
contain at least 20 roots and 10 split blocks, with leverage no greater than
.10. Because these support gates are outcome-blind, they impose no minimum
count for either outcome class. For an unsupported cell, we report its numbers
of roots, split blocks, and fragments but suppress ranking inference.

Within each supported family or subfamily, candidates are ranked by
inverse-probability-weighted Brier risk. Exact ties receive their average rank,
and the lexicographically smallest model identifier represents the point
minimum. We describe a Brier-risk difference of at most .002 as a near tie. A
prespecified descriptive flag identifies ranking instability within a family.
The flag compares candidate rankings across all pairs of supported subfamilies
and is raised if the smallest pairwise Spearman correlation is below .8, or if
different models rank first and the largest cross-subfamily Brier penalty
exceeds .002. This flag is descriptive and is not adjusted for multiple
comparisons. More generally, the count, leverage, near-tie, and instability
thresholds are pragmatic reporting rules rather than formal hypothesis tests or
standardized levels of evidence.

The bootstrap keeps each dependency root intact and retains the paired losses
of all candidates within that root. If several candidates share the smallest
risk in a replicate, all are counted as co-best. We begin with 999 replicates
and add 500 at a time, up to 4,999. Replication stops when both the change in the
interval endpoints and the Monte Carlo standard error of the estimated
quantiles are at most .002. These intervals quantify resampling variation at
the dependency-root level; they do not account for possible residual dependence
among distinct roots belonging to the same split block. The bootstrap seed is
the SHA-256 hash of the ordered fields 20260828, partition, primary-ranking,
support level, family, subfamily, and weighting.

The family-conditioned permutation diagnostic includes only roots that belong
to one family and one supported, prespecified subfamily. Roots that mix families
or subfamilies, or belong to an unsupported subfamily, are excluded intact and
counted. Every included subfamily must pass the root-count, split-block, and
leverage gates. Within each family, we shuffle subfamily labels across eligible
roots while preserving the observed subfamily root counts. The resulting
permutation \(p\)-values are interpreted relative to this root-exchangeability
null. Because subfamily membership is a fixed biological annotation and
residual dependence may remain among distinct roots, these values are used as a
descriptive permutation diagnostic rather than interpreted as exact
randomization-test \(p\)-values. The inverse-probability-weighted (IPW) and
equal-root statistics use the same permutation draw. The seed is the SHA-256
hash of the ordered fields 20260828, partition,
primary-ranking-permutation, and family. We use between 999 and 4,999 draws,
stopping when the Monte Carlo standard error of each weighting-specific
permutation \(p\)-value is at most .01.

These outcome-blind gates supported family-level ranking for all eight families
in the selection and test partitions and for seven of the eight families in
audit. Of the prespecified subfamilies present in each partition, all 22 passed
the selection gate, 18 of 22 passed the test gate, and 9 of 21 passed the audit
gate. Across all observed subfamily cells, application of the support gates
suppressed 542 selection rows, 540 test rows, and 389 audit rows from ranking
inference.

\subsection{Held-out access order and finite-partition estimand}

We prespecified the order in which information became available. First, we
fixed the cohort, sequence views, leakage graph, data splits, candidate library
and predictions, support rules, held-out endpoints, and root orders. We then
completed and sealed the selection analysis and its sensitivities and fixed the
canonical decision from the first root order. Next, we fixed the held-out
evaluator and its seeds, opened and sealed the test partition, and then did the
same for audit. Genome-wide association study (GWAS) and expression
quantitative trait locus (eQTL) annotations were accessed only afterward.
Additional root-order repetitions estimate acquisition burden and decision
stability, but they do not replace the canonical selection. Its certificate
does not carry over to test or audit. The retrospective \(\epsilon=.05\)
randomized-output reanalysis (Appendix~\ref{app:sensitivity}) reused these
frozen partitions, predictions, and root orders without refitting after the
initial \(\epsilon=.02\) audit had been sealed.

\label{app:extended-formulation}

For a realized data partition \(d\), let \(\mathcal I_{d,f}\) contain its
fragments from TE family \(f\). The held-out summaries use the fixed
standardization
\[
 \widehat R_{d,m}=\sum_f\pi_f
 \frac{\sum_{i\in\mathcal I_{d,f}}\omega_i\ell_{im}}
 {\sum_{i\in\mathcal I_{d,f}}\omega_i}.
\]
Here, \(\omega_i\) is the raw inverse probability from outcome-blind family
sampling, and \(\pi_f\) is the fixed family mixture in the complete,
label-blind, coordinate-eligible population. This quantity is the
family-mixture-standardized risk for the realized finite partition. It defines
how the realized homology partition is weighted, but it is not a
design-unbiased estimate for every coordinate-eligible fragment. The ambiguity
set uses the same central family mixture.

We prespecified two sensitivity analyses: equal weight for each root and a
uniform central mixture across families. In the root-balanced analysis, the
item weights within each root--environment cell sum to one. Every candidate is
evaluated on the same revealed items, so model comparisons remain paired under
either target.

\section{Detailed A-HRMS specification}
\label{app:algorithm}

Each dependency root contributes as one intact unit. A batch reveals one or
more consecutive roots from a single environment-signature stratum, together
with the losses of every candidate. There are
\(K=(\sum_{s\in\mathcal S}|s|)\binom{M}{2}\) confidence-sequence coordinates. The initial
quota is \(b=10\) roots per stratum in simulation and RxRx1 and \(b=12\) in the
TE study.

The procedure takes as input the fixed model library, the ordered and batched
root strata, \(\alpha,\rho,\epsilon,b\), and a predictable rule for choosing
strata. It initializes each of the \(K\) two-sided confidence sequences to
\([-1,1]\), with error level \(\alpha/K\) divided equally between the two
tails. It then queues complete batches in the canonical stratum order until at
least \(\min\{b,N_s\}\) roots have been scheduled from every stratum.

After initialization, the procedure updates the robust-regret bounds, default
model, and confidence set at every batch boundary. The acquisition rule chooses
among strata that still contain unrevealed roots. The chosen batch is recorded
before its labels or losses are accessed. All roots in that batch are then
revealed in their fixed order, the affected confidence sequences are updated,
and the aggregate bounds and costs are recalculated. The procedure stops when
Equation~\eqref{eq:stopping} holds or when no root remains. At the final
boundary, it checks certification before declaring exhaustion. The output
contains the default model, confidence set, optimized mixture weights and
certificate, stopping point and reason, acquisition costs and trajectory, and
final simultaneous bounds.

Table~\ref{tab:design-choice-status} separates scientific targets from operating
values and implementation details. Fixing these choices in advance prevents
outcome-driven tuning, but does not make the operating values scientifically
calibrated.

\begin{table}[htbp]
  \centering
  \caption{Role and interpretation of principal fixed design choices.}
  \label{tab:design-choice-status}
  \small
  \begin{tabular}{@{}>{\raggedright\arraybackslash}p{.22\linewidth}>{\raggedright\arraybackslash}p{.31\linewidth}>{\raggedright\arraybackslash}p{.41\linewidth}@{}}
    \toprule
    Choice & Role & Interpretive status \\
    \midrule
    Brier loss & Proper score bounded in \([0,1]\) & Scientific loss choice that
      also enables the concentration argument \\
    \(\alpha=.05\) & Simultaneous error probability & Conventional confidence
      level, not a biological cutoff \\
    \(\rho=.25\) & Allowed departure from the center mixture & Uncalibrated
      operating value; TE sensitivities use .10 and .50 \\
    \(\epsilon=.05\) & Library-relative Brier-risk tolerance & Frozen
      retrospective value (initial set-wide runs used .02); uncalibrated \\
    Set-wide, pure, or randomized output & Determines which action receives the
      certificate & Scientific choice between later flexibility, one model, and
      expected risk under a randomized draw \\
    Minimum-support and instability requirements & Suppress sparse or unstable descriptive
      cells & Pragmatic reporting rules, not tests or standardized evidence
      thresholds \\
    Seeds, batches, iteration caps, and tie rules & Make the frozen replay
      deterministic and reproducible & Implementation choices with no independent
      biological meaning \\
    \bottomrule
  \end{tabular}
\end{table}

At each replay boundary, the engine default breaks exact upper-bound ties with
the plug-in robust-regret estimate. It clips each
coordinate betting estimate to its current confidence interval, then uses the
lexicographically smallest model identifier if a tie remains. The single-pure
terminal instead chooses the lexicographically smallest model within
\(10^{-12}\) of the minimum upper bound. The canonical TE model carried into
held-out evaluation is the lexicographically smallest exact upper-bound
minimizer and does not use the plug-in estimate.

\subsection{Closed-form coordinate update and ambiguity optimization}

Consider one coordinate with population size \(N\), support \([L,U]\) with
\(L<U\), range \(c=U-L\), and error probability \(\alpha_j\). For
\(t=0,\ldots,N\), let \(S_t=\sum_{i=1}^tX_i\), with \(S_0=0\). We use the empirical-Bernstein
test-supermartingale from Equation~(3.10) and Theorem~3.2 of
\citet{waudbysmith2020confidence}, with the predictable plug-in strategy from
their Equation~(3.13). Because \(\alpha_j\) is two-sided, each tail contributes
\(h_j=\log(2/\alpha_j)\). The range \(c\) determines the initial variance, the
maximum bet, and the empirical-Bernstein penalty. In the expressions below,
\(\widehat\mu_{t-1}\) is the predictable estimate, \(z_t\) and \(w_t\) are
finite-population corrections, \(\lambda_t\) is the capped predictable bet,
and \(\psi_t\) is the log-mgf penalty. Here \(w_t\) is unrelated to the
model-mixture vector \(w\). For each update \(t=1,\ldots,N\),
\[
\begin{aligned}
 \widehat\mu_{t-1}
   &=\{(L+U)/2+S_{t-1}\}/t,
 &V_{t-1}
   &=c^2/4+\sum_{i<t}(X_i-\widehat\mu_{i-1})^2,\\
 z_t&=\frac{S_{t-1}}{N-t+1},
 &w_t&=\frac{t-1}{N-t+1},\\
 \lambda_t
   &=\min\!\left\{\sqrt{\frac{2h_j}{V_{t-1}\log(1+t)}},\frac{1}{2c}\right\},
 &\psi_t
   &=\frac{-\log(1-c\lambda_t)-c\lambda_t}{4}.
\end{aligned}
\]
Define \(A_t=\sum_{i\leq t}\lambda_i(X_i+z_i)\),
\(B_t=\sum_{i\leq t}\lambda_i(1+w_i)\), and
\(P_t=\sum_{i\leq t}4(X_i-\widehat\mu_{i-1})^2\psi_i/c^2\). The probabilistic
interval has center \(A_t/B_t\) and half-width \(\{P_t+h_j\}/B_t\). We
intersect it with the deterministic finite-population interval
\[
 \left[\frac{S_t+(N-t)L}{N},\frac{S_t+(N-t)U}{N}\right]
\]
and set both endpoints to \(S_N/N\) after all values have been revealed. Each
coordinate receives error probability \(\alpha/K\), divided equally between
the two tails. If the probabilistic and deterministic intervals do not
intersect, the procedure returns the deterministic interval. This fallback
keeps the algorithm defined outside event \(\mathcal G\) and is
conservative because the deterministic interval always contains the
complete-frame mean. The robust-regret theorem uses simultaneous coverage of
these coordinate intervals as its statistical input. We checked the recurrence
with one-step examples, every permutation of small populations, and adaptive
interleavings.

For a vector \(v\) and central mixture \(\pi\), we calculate
\(\max_{q\in\Q}q^\top v\) using the Karush--Kuhn--Tucker (KKT) conditions.
For a nonempty candidate active set \(A\subseteq\E\), write
\(P_A=\sum_{e\in A}\pi_e\) and
\(\bar v_A=P_A^{-1}\sum_{e\in A}\pi_ev_e\). In the nondegenerate case where
\(\rho>(1-P_A)/P_A\) and the weighted variance is positive, define
\[
 a_A=\frac{\sqrt{\sum_{e\in A}\pi_e(v_e-\bar v_A)^2}}
 {P_A\sqrt{\rho-(1-P_A)/P_A}},
 \qquad \tau_A=\bar v_A-a_A.
\]
The candidate has
\(q_e=\pi_eP_A^{-1}\{1+(v_e-\bar v_A)/a_A\}\) for \(e\in A\), and
\(q_e=0\) otherwise.
After sorting \(v\) from largest to smallest, the search examines at most
\(E\) prefixes. We use the first nonnegative candidate satisfying
\(v_e\geq\tau_A\) on the candidate prefix and \(v_e\leq\tau_A\) outside it;
zero-weight boundary entries are discarded from the positive support. If
\(\rho=0\), the solution is \(q=\pi\); a
constant \(v\) also uses \(\pi\). When the radius reaches the maximizing face
of the simplex, the solution assigns mass to the maximizing entries in
proportion to \(\pi\). We checked this analytic solution against independent
sequential least-squares programming (SLSQP) and an optional CVXPY reference
solver in boundary, tie, and permutation cases.

The mixed-strategy optimizer uses constraint generation. A master linear
program gives a lower bound, and the support calculation above separates every
comparator. The returned feasible weights are evaluated independently against
all comparators to obtain the upper value used for certification. The target
gap tolerance is \(10^{-8}\); a replay is accepted only when the upper-minus-lower
gap is at most \(10^{-7}\).

\subsection{Exact comparator rules}

Let \(u_s(t)\) be the number of roots not yet revealed in stratum \(s\), and
let \(\mathcal A_t=\{s:u_s(t)>0\}\) contain the strata that are still
available. Let \(A_s>0\) be the fixed, outcome-blind frame mass assigned to
stratum \(s\); in the TE study it is the sum of raw inverse-probability locus
weights. Define
\[
 W_{s,e}^{mk}(t)=\overline\mu_{s,e}^{mk}(t)
                  -\underline\mu_{s,e}^{mk}(t).
\]
For reversed pairs set \(W_{s,e}^{km}(t)=W_{s,e}^{mk}(t)\), and set
\(W_{s,e}^{mm}(t)=0\).
Every acquisition rule chooses a stratum and reveals the next consecutive batch
in its common fixed order. Let \(\mathcal F_t\) be the sigma-field generated by
the information available immediately before the \(t\)th randomized stratum
choice. The two randomized
rules draw \(J_t\in\mathcal A_t\) with probabilities
\[
 \Pr(J_t=s\mid\mathcal F_t)=
 \begin{cases}
  \displaystyle\frac{u_s(t)}{\sum_{v\in\mathcal A_t}u_v(t)},
    &\text{remaining-root proportional (Uniform)},\\[6pt]
  \displaystyle\frac{A_s}{\sum_{v\in\mathcal A_t}A_v},
    &\text{nominal prevalence (frame-proportional)}.
 \end{cases}
\]
The remaining-root proportional rule gives the same stratum probabilities as a
uniform draw from all unrevealed roots, but does not change the order within the
chosen stratum. Under frame-proportional acquisition, \(A_s\) remains fixed
until stratum \(s\) is exhausted. These acquisition probabilities are not the
same as the environment mixture weights \(q_e\).

After initialization, round robin cycles from index zero through the
canonically sorted environment signatures. It skips exhausted strata and
resumes after the stratum most recently chosen. The other deterministic rules
use
\[
\begin{aligned}
 a_s^{\mathrm{width}}(t)
   &=\max_{e\in s}\max_{m<k}\beta_{s,e}W_{s,e}^{mk}(t),\\
 \widetilde e(t)
   &=\mathop{\argmax}_{e\in\cup_{v\in\mathcal A_t}v}^{\mathrm{canonical}}
     \max_{k\ne\widehat m(t)}
     \overline\Delta_e^{\,\widehat m(t)k}(t),\\
 a_s^{\mathrm{worst}}(t)
   &=\max_{k\ne\widehat m(t)}\beta_{s,\widetilde e(t)}
     W_{s,\widetilde e(t)}^{\,\widehat m(t)k}(t),
 \quad s\in\{v\in\mathcal A_t:\widetilde e(t)\in v\}.
\end{aligned}
\]
The maximum-width rule chooses the canonical stratum with the largest
\(a_s^{\mathrm{width}}\). This score weights the interval width by the
stratum's contribution to risk. The worst-environment rule first identifies
\(\widetilde e(t)\) among environments with unrevealed roots. It then chooses
the containing stratum with the largest \(a_s^{\mathrm{worst}}\), using the
canonical order to break ties. This rule targets the largest environment-level
upper loss difference that can still be reduced for the current default model;
it does not separately optimize over \(\Q\).

\subsection{Acquisition-score interpretation and computational details}

After the common initialization, let \(k_m(t)\) and \(q_m(t)\) be the
competitor and mixture that jointly maximize the upper robust-regret bound for
retained model \(m\). Certificate-directed A-HRMS assigns the following score
to every stratum that still has an unrevealed batch:
\begin{equation}
 a_s(t)=\max_{m\in\C(t)}\max_{e\in s}
 q_{m,e}(t)\beta_{s,e}
 \left\{\overline{\mu}_{s,e}^{m\,k_m(t)}(t)
 -\underline{\mu}_{s,e}^{m\,k_m(t)}(t)\right\}.
 \label{eq:acquisition-score}
\end{equation}
The score favors strata with a wide unresolved pairwise-loss interval when that
interval also contributes strongly to finite-frame risk and to the
least-favorable mixture of a retained model. Appendix~\ref{app:theory-details}
derives this local interpretation. It does not imply that the resulting
acquisition sequence is globally optimal.

The two mixture-directed variants use the current feasible strategy
\(\widehat w(t)\). Let \((\widehat k_{\mathrm{mix}}(t),
\widehat q_{\mathrm{mix}}(t))\) attain \(\widetilde U_{\mathrm{mix}}(t)\). The
mixture-certificate score is
\[
 a_s^{\mathrm{mix}}(t)=\sum_{e\in s}\widehat q_{\mathrm{mix},e}(t)\beta_{s,e}
 \sum_{m\in\M}\widehat w_m(t)W_{s,e}^{m\widehat k_{\mathrm{mix}}(t)}(t).
\]
The mixture worst-environment rule first chooses
\[
 \widetilde e_{\mathrm{mix}}(t)\in
 \mathop{\argmax}_{e\in\cup_{v\in\mathcal A_t}v}^{\mathrm{canonical}}
 \max_{k\in\M}\sum_{m\in\M}\widehat w_m(t)
 \overline\Delta_e^{mk}(t),
\]
then chooses a canonical maximizing comparator \(\widetilde k_{\mathrm{mix}}(t)\)
and scores each containing stratum by
\(\beta_{s,\widetilde e_{\mathrm{mix}}(t)}
\sum_{m\in\M}\widehat w_m(t)
W_{s,\widetilde e_{\mathrm{mix}}(t)}^{m\widetilde k_{\mathrm{mix}}(t)}(t)\), for
\(s\in\mathcal A_t\) containing \(\widetilde e_{\mathrm{mix}}(t)\).
All quantities are recomputed at each batch boundary.

The six shared policies are A-HRMS, Remaining count, Frame-proportional, Round
robin, Widest bound, and Worst setting. Ties are broken lexicographically, and
all policies share within-stratum orders derived deterministically from a seed
fixed before outcome access. Validity requires the frame and these orders to
remain independent of candidate losses. TE costs are reported by batches,
roots, fragments, bases, predictions, and feature computations.

\subsection{Complexity and scaling}
\label{app:complexity}

The confidence-sequence state has size \(\Theta(K)\). Because
\(\sum_{s\in\mathcal S}|s|\leq|\mathcal S|E\),
\(K\leq|\mathcal S|E\binom{M}{2}\). When root signatures contain few environments, the
actual value can be much smaller. Two factors drive this scaling. Each extra
environment in a root signature creates another block of coordinates, and the
number of candidate pairs grows quadratically with the library size.

Suppose root \(r\in\mathcal R_s\) contains \(n_r\) evaluation items. Revealing
it requires the candidate loss summaries and updates
\(|s|\binom{M}{2}\) coordinates, giving time
\(O(n_rM+|s|M^2)\). The costs of all roots in a batch are added.

After each batch, aggregating the coordinate bounds into the
\(M\times M\times E\) arrays of environment-specific pairwise differences
costs \(O(K+M^2E)\). Recomputing the point, lower, and upper robust regrets
requires about \(3M^2\) optimizations over the allowed environment mixtures.
The vectorized calculation costs \(O(M^2E)\). The exact active-set fallback
sorts the \(E\) coordinates and may inspect \(E\) prefixes, giving the more
conservative bound \(O(M^2E^2)\). Therefore, if \(R_T\leq R\) roots are
acquired in \(T\) batches, a conservative bound excluding mixed-strategy
optimization is
\[
  O\!\left(
    M\sum_{r\ \mathrm{revealed}}n_r
    +T\{K+M^2E^2\}
  \right),
\]
where \(M^2E^2\) becomes \(M^2E\) on the vectorized path. The working state is
\(O(K+M^2E+R)\), where \(R\) is the number of dependency roots in the frame;
this excludes unrevealed item-level candidate losses. This bound assumes that
the implementation stores summaries for each batch and only the final \(K\)
bounds. Storing a complete snapshot after every batch would instead require
\(O(TK)\) memory. Each mixture-certification boundary additionally solves a master
linear program in \(M+1\) variables and, per iteration, calls \(M\)
\(E\)-dimensional separators, with at most 100 iterations. Its cost depends on
the generated cuts and solver. For pure and set-wide calculations, the main per-batch cost is the
repeated optimization over environment mixtures, not the acquisition score.

\section{Auxiliary theoretical guarantees and consequences}
\label{app:theory-details}

The candidate library is finite, and the fixed set of finite-frame mixtures is
nonempty and compact. These facts ensure that the robust-regret bounds and a
default model exist. The chi-squared set in Equation~\eqref{eq:ambiguity} meets
these conditions whenever \(\rho\geq0\). Because \(\Delta^M\) is compact and
\(\Gamma_{\mathrm{mix}}\) is continuous, an optimized mixture also exists.

The proof extends beyond our experimental specification in two respects. First,
it applies to any fixed, nonempty, compact set of environment mixtures within
the simplex. Second, the equal allocation \(\alpha/K\) can be replaced by any
coordinate-specific error probabilities fixed before acquisition, provided
that they sum to at most \(\alpha\). The union bound does not require
independence among coordinates. Each coordinate guarantee already covers every
local time at which its stratum advances. Therefore, predictably switching
between strata requires no additional correction at the global checkpoints.

\begin{proof}[Proof of Lemma~\ref{lem:interleaving}]
For coordinate \(j\), let \(C_{j,n}\) be its interval after \(n\) local
reveals, let \(N_j\) be its finite-population size, and let
\(A_j=\{\mu_j\in C_{j,n}\text{ for every }0\leq n\leq N_j\}\).
By assumption, \(\Pr(A_j)\geq1-\alpha_j\). If \(n_j(t)\) is the number of
times the predictable interleaving has advanced coordinate \(j\) by global
time \(t\), then \(A_j\) implies
\(\mu_j\in C_{j,n_j(t)}\) for every \(t\), regardless of how \(n_j(t)\) was
chosen. Writing \(\mathcal G=\cap_j A_j\), event \(\mathcal G\) implies simultaneous
coverage after every global acquisition. The union bound gives
\(\Pr(\mathcal G)\geq1-\sum_j\alpha_j\).
\end{proof}

\paragraph{Stability and the acquisition score.}
To describe sensitivity to small changes, write \(\Gamma_m(D)\) for
Equation~\eqref{eq:robust-regret} calculated from a table \(D\) of
environment-specific pairwise Brier-loss differences. For two tables \(D\) and
\(D'\),
\begin{equation}
 \left|\Gamma_m(D)-\Gamma_m(D')\right|
 \leq \max_{e,k}\left|D_e^{mk}-D_e^{\prime\,mk}\right|.
 \label{eq:robust-lipschitz}
\end{equation}
For any fixed environment mixture and comparison model, the weighted change
cannot exceed the largest change in an individual table entry because the
mixture weights are nonnegative and sum to one. Taking the maxima over mixtures
and comparison models preserves this bound. Consequently,
\[
 0\leq \RRhi_m(t)-\RRlo_m(t)
 \leq \max_{e,k}
 \left\{\overline\Delta_e^{mk}(t)-\underline\Delta_e^{mk}(t)\right\}.
\]
Suppose \((q_m(t),k_m(t))\) achieves the upper robust-regret bound. Evaluating a
perturbed loss-difference table at that same feasible mixture and comparison
model produces a supporting linear lower bound. The mixture weight
\(q_{m,e}(t)\) is therefore a valid subgradient coefficient for environment
\(e\). Before deterministic clipping, \(q_{m,e}(t)\beta_{s,e}\) is the
coefficient for coordinate \((s,e)\). Clipping cannot increase sensitivity, so
the implementation uses this coefficient as a conservative local-sensitivity
proxy at a saturated aggregate bound. Equation~\eqref{eq:acquisition-score}
multiplies it by the unresolved interval width and chooses the largest
available contribution. This does not show that the greedy choice is globally
optimal, either for the next batch or for the full acquisition sequence.

\begin{proof}[Proof of Theorem~\ref{thm:anytime}]
Fix \(t\) and suppress its argument.
Equation~\eqref{eq:aggregate-cs} preserves coordinate coverage because all
multipliers are nonnegative and fixed; intersecting with the valid
\([-1,1]\) range also preserves coverage. For fixed \((m,k,q)\), summing its lower
or upper contrast bounds against \(q_e\geq0\) preserves order. Maximizing all
three expressions over the same feasible domain yields the sandwich, although
their maximizers need not coincide. If
\(m^\star\in\argmin_{m\in\M}\Gamma_m\), then
\(\RRlo_{m^\star}\leq\Gamma_{m^\star}\leq\min_j\RRhi_j\), hence
\(m^\star\in\C\). The stopping claim follows from the upper sandwich. The
selected default is in \(\C\) because its lower certificate cannot exceed its
own upper certificate, which equals \(\min_j\RRhi_j\).
For any \(w\in\Delta^M\), convexly combining the covered pairwise contrasts
preserves their upper bounds. Maximizing over \(q\) and \(k\), then minimizing
over \(w\), gives
\(\Gamma_{\mathrm{mix}}(w_U^\star)\leq
\RRhi_{\mathrm{mix}}\). This holds for the data-dependent optimizer because
event \(\mathcal G\) is simultaneous over all model pairs. The same argument
certifies any feasible data-dependent mixture at its evaluated upper value;
exact minimization is needed only to attain the ideal optimized certificate.
\end{proof}

\paragraph{Full-frame exactness.}
Let \(T\) be the time at which every dependency root has been revealed. At that
point, the confidence intervals equal the exact prespecified weighted means in
the finite evaluation frame. Therefore,
\[
\begin{aligned}
 \C(T)&=\argmin_{m\in\M}\Gamma_m,
 &\widehat m(T)&\in\argmin_{m\in\M}\Gamma_m,\\
 U_{\mathrm{set}}(T)&=U_{\mathrm{pure}}(T)=\min_{m\in\M}\Gamma_m,\\
 U_{\mathrm{mix}}(T)&=\min_{w\in\Delta^M}\Gamma_{\mathrm{mix}}(w).
\end{aligned}
\]
The set-wide and single-pure conditions at \(T\) hold if and only if
\(\min_m\Gamma_m\leq\epsilon\); the mixed condition holds if and only if its
displayed optimum is at most \(\epsilon\). Exact minimization need not imply
certification because even the best allowed output may exceed the tolerance.

\paragraph{Consequence of randomized-output certification.}
Equation~\eqref{eq:mixed-regret} draws one fixed candidate according to the
optimized weights; it does not average predictions. Event \(\mathcal G\)
covers every weight vector at once, so optimizing the weights changes only the
certification target, not the candidates, losses, or stochastic guarantee.

\paragraph{Design-assumption boundary.}
Several design conditions must hold. The trained candidate library must be
fixed before selection. Acquiring a dependency root must reveal the label and
Brier loss of every candidate for every item in that root, and the predefined
root membership must keep related items together. Each root-level loss
difference must stay within its stated bounds. Before sequential access begins,
the analysis must also fix the allowed environment mixtures, complete
evaluation frame, target weights, batches, and environment signature of each
root. Signatures and family or subfamily support rules may use only outcome-free
metadata. The acquisition rule may use model losses already revealed, but it
cannot inspect an unrevealed loss. These are assumptions of the study design,
not results established by the certificate.

Dependency roots are indivisible reveal units, but they need not be independent
or identically distributed biological or stochastic units. Batching limits how
often the bounds may be inspected without changing the root-level
contributions. The certificate is conditional on this finite collection. It
does not validate the sampling design or leakage controls, support inference to
a wider population, cover an environment missing from the frame, or permit a
new candidate to be added after selection results have been inspected.

More broadly, all guarantees depend on the stated coordinate bounds and design
assumptions. They do not establish that the numerical optimizer is correct,
prove that SHA-256 priorities behave as uniform permutations, or validate the
construction of the evaluation items, dependency roots, simulations, tables,
or figures.

\section{TE sensitivities, diagnostics, and external annotation}
\label{app:sensitivity}

\subsection{Randomized-output analysis and tolerance chronology}

\paragraph{Frozen retrospective reanalysis at \(\epsilon=.05\).}
The prospective outcome-blind protocol prespecified set-wide selection at
\(\epsilon=.02\); after sealing selection, test, and audit, we fixed a
retrospective three-target amendment at \(\epsilon=.05\) reusing the identical
frozen predictions, losses, partitions, weights, and 20 root orders without
refitting. Section~\ref{sec:te} and Figure~\ref{fig:mixed-heldout} report the
resulting comparisons (canonical single-pure stopped at 5,557 roots on
\texttt{sgd\_te\_k5\_a1e4}): randomized output reduced certification cost in
every order without consistently improving held-out risk (slightly higher
robust regret than the pure model on test, lower on untouched audit).

\paragraph{Original prespecified set-wide analysis at \(\epsilon=.02\).}
Under the initial \(\epsilon=.02\), \(\rho=.25\) set-wide specification with
the same weights and family center, selection used a mean 6,667.6 roots under
A-HRMS and 6,469.8 under frame-proportional acquisition across 20 orders
(selecting canonical model \texttt{lr\_te\_k6\_c1}). Sensitivities to \(\rho\),
root weighting, family center, and \(\epsilon\) used 88.3\%--99.8\% of roots.

\subsection{Frozen diagnostic analyses}

We fit a composition-only diagnostic logistic regression. Its
features are the guanine-cytosine (GC) fractions of the 128-, 256-, and 512-bp
windows and the full fragment, together with log-transformed fragment length.
The model uses liblinear, \(C=1\), seed 42, and the same training-only fitting
and calibration roots as the sequence library. It is a diagnostic and is never
eligible for selection. Separately, we divide 512-bp GC fraction and fragment
length into family-specific tertiles defined from training data. We analyze
these two variables separately, and require at least 50 roots in a held-out
cell. The diagnostics ask whether simple sequence composition could explain
some of the signal or variation in ranking; they do not identify a biological
mechanism.

We did not fit a pure-flank classifier because flanking sequence was absent
from the fixed four-view homology graph. We also did not stratify by
mappability because no mappability track had been fixed before the cohort was
frozen. Changing the 80/80 homology threshold would require a new split and
complete retraining, so we do not report a post-hoc threshold analysis.

The pooled, raw-IPW Brier losses of the composition model were .1133 on test
and .1202 on audit. For the \(\epsilon=.02\) canonical model
(\texttt{lr\_te\_k6\_c1}), strict-negative mean predicted probabilities were
.1252 and .1835 (versus .1110 and .1741 for the composition control). Pooled
composition values use a different target than Table~\ref{tab:te-absolute-references}.
Across supported families, \texttt{lr\_te\_k6\_c1} ranked 1--22 on test and
3--22 on audit.

\subsection{Post-hoc absolute references}

After sealing the original \(\epsilon=.02\) selection and audit analyses, we compared four references on
the same target: that canonical model (\texttt{lr\_te\_k6\_c1}), the range across all 24 candidates, a
constant model fitted on training data, and the prespecified composition
control. This comparison uses the fixed predictions, labels, roots, inverse
sampling weights, and family center. The constant model predicts the
inverse-weighted prevalence in training and never uses a held-out outcome.

For uncertainty, a paired bootstrap resamples complete dependency roots within
their fixed family-signature strata. Roots containing several families remain
synchronized, test and audit are resampled separately, and candidate and
composition-model losses remain paired within each draw. The diagnostic uses
1,999 replicates with fixed SHA-256-derived seeds. These post-hoc comparisons do
not change the selected model, certify generalization, or make the composition
control retrospectively eligible for A-HRMS. Table
\ref{tab:te-absolute-references} reports the absolute risks.

\begin{table}[ht]
  \centering
  \caption{Post-hoc absolute-performance references on the same frozen family
  center. ``Frame-best'' and ``frame-worst'' are retrospective finite-partition
  references chosen separately on test and audit, not selection procedures.}
  \label{tab:te-absolute-references}
  \small
  \begin{tabular}{@{}lrr@{}}
\toprule
Reference & Test Brier & Audit Brier \\
\midrule
Training-only constant & .1066 & .1101 \\
Composition-only control & .1002 & .1214 \\
Frame-best frozen candidate & .0964 & .1060 \\
Canonical lr\_te\_k6\_c1 & .0982 & .1197 \\
Frame-worst frozen candidate & .1040 & .1236 \\
\midrule
Candidates beating training constant & 24/24 & 19/24 \\
\bottomrule
\end{tabular}

\end{table}

The 24-model library was not numerically redundant. Among its 276 pairs,
selection-frame prediction correlations ranged from .463 to .968, with a
median of .679, and no pair met the prespecified definition of an exact or near
duplicate. On audit, the canonical model performed worse than the training-only
constant and similarly to the composition control. A post-hoc paired bootstrap
of 1,999 whole-root samples estimated the canonical-minus-composition Brier
difference as \(-.00205\) on test (95\% interval \([-.00423,.00020]\)) and \(-.00168\) on
audit (\([-.00404,.00053]\)).

The frozen candidate with the lowest retrospective audit loss,
\texttt{lr\_w512\_k6\_c1}, was .01541 below the composition control. Its
conditional bootstrap interval was \([-.01883,-.01184]\). This interval treats the
post-hoc winner as fixed and does not repeat the 24-model selection in each
bootstrap sample. It therefore is not post-selection evidence that this model
is superior. Overall, the candidates had meaningfully different point
predictions, but the canonical choice transferred weakly to the audit frame.

The canonical model's Brier loss increased by .02152 from test to audit. An
algebraic decomposition assigns \(+.01596\) of this change to Alu and \(+.00607\) to
L1, with smaller positive and negative contributions from the other families.
Because L1 failed the audit minimum-support requirement for ranking, its contribution is
descriptive only. Holding the family center fixed localizes the change to
within-family terms, but does not show whether it arose from homology structure,
sequence composition, or heterogeneous model performance. The sealed
hierarchical-heterogeneity results gave the prespecified descriptive flag for
all four eligible test families and both eligible audit families. Whole-root
permutation analyses did not support those flags: test-family \(p\)-values
ranged from .4060 to .8520 and audit-family values from .7575 to .8110. On
test, 44 of 52 root-bootstrap results reached the precision target and 8
reached the replication cap; the corresponding audit counts were 28 of 32 and
4.

\begin{figure}[htbp]
  \centering
  \includegraphics[width=.78\linewidth]{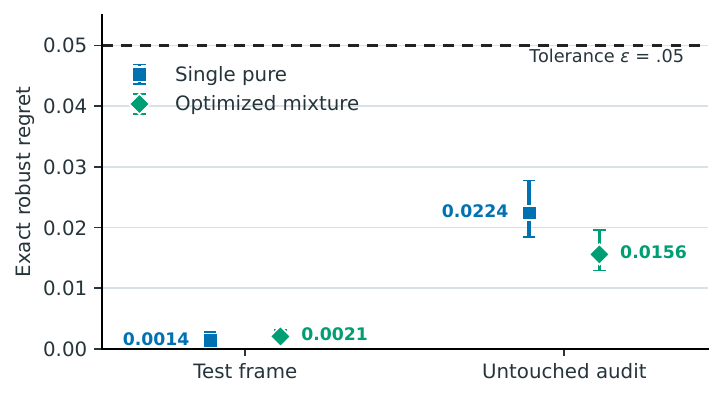}
  \caption{\textbf{Both TE outputs met the retrospective \(\epsilon=.05\) tolerance
  on held-out frames.} Points are exact finite-frame robust regret; bars are
  95\% intervals from 1,999 root-bootstrap replicates. The optimized mixture
  was slightly worse on test and better on untouched audit than the selected
  pure model. These separate-frame results do not inherit the selection
  certificate.}
  \label{fig:mixed-heldout}
\end{figure}

Figure~\ref{fig:mixed-heldout} compares the two certification targets on the
held-out TE frames.

\subsection{Exploratory post-audit GWAS and eQTL support gating}

The frozen outcome chronology did not access external annotations until the
untouched audit result had been sealed. We obtained genome-wide association
study (GWAS) data from the Open Targets Platform
\citep{ochoa2021opentargets}, specifically release 26.06, released 24 June
2026, using the credible-set and study Parquet files. We restricted these data
to studies of type GWAS, retained variants from the Platform's 95\% credible
sets, and joined trait descriptions by study identifier
\citep{opentargets2026credible}. We obtained expression quantitative trait
locus (eQTL) data from the Genotype-Tissue Expression (GTEx) project
\citep{gtex2020atlas}, specifically the open-access GTEx Analysis V11 cis-eQTL
Sum of Single Effects (SuSiE) fine-mapping archive. From this archive, we
extracted tissue, gene, allele, posterior inclusion probability (PIP), and
credible-set fields \citep{gtex2026v11}. We checked the downloaded Open Targets
partitions and GTEx archive against provider-supplied MD5 checksums where
available and recorded our own SHA-256 checksums.

The cohort and both external resources use GRCh38, so no genome-build
conversion was required. We represented each source variant as
\(\texttt{chromosome:one-based-position:reference:alternate}\), with uppercase
alleles and without a \texttt{chr} prefix. We performed minimal allele
normalization by trimming common suffixes and then prefixes while retaining at
least one base in each allele. The corresponding genomic interval was
\([\mathrm{position}-1,\mathrm{position}-1+|\mathrm{reference}|)\). For every
intersection, the reported reference allele was required to match the fixed
hg38 sequence; mismatches were rejected rather than subjected to undocumented
strand or allele corrections.

For each fragment with a positive annotation-overlap label, the pipeline
reconstructed all proximal and distal enhancer-like cCRE overlaps satisfying
the primary 50\% rule. The exact intersection of the fragment and cCRE defined
the target interval. GWAS and eQTL variants were intersected and reported
separately; a combined cross-source match required the same minimally normalized
allele to occur in both resources. Such a match was treated only as
variant-level overlap and not as evidence of colocalization. We used PIP = .10
as a lower exploratory threshold and PIP = .50 as a higher-threshold
sensitivity analysis. Neither value was treated as a standardized level of
evidence. This post-audit analysis reopened the labeled cohort once to construct
a deduplicated comparison set of fragments with positive cCRE annotation
overlap. No candidate model was refitted.

Where support permitted, we reported counts by family, subfamily, cCRE class,
trait description, eQTL tissue, and target gene. A ranking comparison required
at least 50 externally annotated dependency roots, 20 external dependency
components, 10 distinct variants, and 50 annotation-overlap-positive roots
without the corresponding external annotation. If any criterion failed, we
reported only descriptive overlap counts and treated
external-annotation-associated ranking differences as unresolved.

Because every fragment in this analysis had a positive cCRE
annotation-overlap label, candidate comparisons used the mean positive-class
score, Brier loss restricted to positive-label fragments, sensitivity at a
probability threshold of .5, and the corresponding positive-class Brier
ranking. These quantities do not estimate full-classifier risk and cannot
establish population-level genomic enrichment, mediation, colocalization, a
disease mechanism, or causality. The count-based criteria are pragmatic
minimum-support rules for reporting rather than a formal power calculation,
statistical test, or standardized evidence threshold.

When the support criteria were met, an adaptive union-unit cluster bootstrap
provided a 95\% interval for the difference between externally annotated
fragments and the remaining annotation-overlap-positive fragments. A union unit
connected dependency roots sharing a normalized variant or external dependency
component, and complete union units were resampled together. We began with 999
replicates and added 500 at a time, up to 4,999, until both the change in
interval endpoints and the Monte Carlo standard error of the estimated
quantiles were at most .002. The seed was the 64-bit integer represented by the
first 16 hexadecimal digits of the SHA-256 hash of a canonical JSON tuple
containing, in order, 20260828, the partition, medical-analysis tag, evidence
set, and threshold.

At the lower exploratory PIP threshold, the test and audit partitions together
contained 104 fragments with GWAS annotations and 76 with cis-eQTL annotations.
Only the test-partition GWAS analysis met the support criteria, with 64
annotated dependency roots. For the canonical model, Brier loss among the
annotated positives was .5423. The difference between annotated and other
positives was \(-.0548\) (95\% bootstrap interval \([-.1086,-.0019]\); 3,999
replicates; target precision reached). The canonical model ranked fourth in
both groups. The remaining 11 combinations of partition, evidence set, and
threshold did not meet the support criteria and were therefore restricted to
descriptive reporting.

\section{Numerical results and failure cases}
\label{app:numerical}

\paragraph{Simulation plan in ADEMP form.}

We describe the fixed simulation using the aims, data-generating mechanisms,
estimands, methods, and performance measures (ADEMP) framework
\citep{morris2019simulation}.

\emph{Aims and estimands.}
The coverage design asks whether all confidence intervals cover simultaneously
as dependence within roots changes. The decision design asks how feasibility,
model choice, and acquisition cost change with the feature--label correlation
in the focal context. The main quantities of interest are exact finite-frame
robust regret, the selected model's excess robust regret above the optimum, and the
numbers of roots and examples revealed before certification or exhaustion.

\emph{Data-generating mechanisms.}

The coverage design uses the following feature generator for environment \(e\),
root \(r\), and item \(i\):
\begin{align}
 Y_{eri}&\sim\operatorname{Bernoulli}(.5),\qquad Z_{eri}=2Y_{eri}-1,\nonumber\\
 X^{(s)}_{eri}&=Z_{eri}+U^{(s)}_{er}+\varepsilon^{(s)}_{eri},\nonumber\\
 X^{(p)}_{eri}&=\gamma_eZ_{eri}+U^{(p)}_{er}+\varepsilon^{(p)}_{eri},\label{eq:simulation-dgp}\\
 \widehat p_{m,eri}&=\operatorname{logit}^{-1}\!\left(
 \frac{a_mX^{(s)}_{eri}+b_mX^{(p)}_{eri}+c_m}{T_m}\right),
 \qquad \ell_{m,eri}=(\widehat p_{m,eri}-Y_{eri})^2.\nonumber
\end{align}
The two root effects are independent Gaussian variables shared by all items in
the same root. The item-level noise variables are also Gaussian but independent
across items. Root sizes follow a rounded and truncated lognormal distribution
with mean multiplier one, log-scale \(.55\), minimum one, and maximum 50 around
a nominal mean of ten. Each prediction rule has a fixed coefficient tuple
\((a_m,b_m,T_m,c_m)\); no model is refitted within a repetition. The design
varies residual intraclass correlation (ICC) while keeping the three
context-specific signal coefficients \(\gamma=(-1.8,0,1.8)\) fixed. The ten coefficient tuples
are
\[
\begin{gathered}
(1.35,0,1,0),\ (.95,.1,1.15,0),\ (.25,\pm1.45,1,0),\\
(.85,\pm.7,1,0),\ (.45,1.05,.65,0),\ (1.3,0,1.55,0),\\
(59/60,-.4,.8,0),\ (59/60,.4,1,0).
\end{gathered}
\]

The decision design retains
\(Y_{eri}\sim\operatorname{Bernoulli}(.5)\) and \(Z_{eri}=2Y_{eri}-1\) above,
but uses the standardized correlation parameterization
\begin{align}
 R^{(j)}_{eri}
 &=\sqrt{\kappa}\,U^{(j)}_{er}
   +\sqrt{1-\kappa}\,\varepsilon^{(j)}_{eri},\qquad j\in\{s,p\},\nonumber\\
 X^{(s)}_{eri}
 &=r_sZ_{eri}+\sqrt{1-r_s^2}\,R^{(s)}_{eri},\nonumber\\
 X^{(p)}_{eri}
 &=r_eZ_{eri}+\sqrt{1-r_e^2}\,R^{(p)}_{eri}.
 \label{eq:standardized-simulation-dgp}
\end{align}
The \(U\)'s and \(\varepsilon\)'s are independent standard-normal variables.
Under this construction, both features have unit marginal variance,
\(\operatorname{Corr}(X^{(s)},Z)=r_s\),
\(\operatorname{Corr}(X^{(p)},Z)=r_e\), and residual ICC \(\kappa\).
We set \(r_s=.5\) and \(\kappa=.3\), and use \(r_e=.5\) in seven contexts. In
the focal context, we set \(r_e=r_{\mathrm{foc}}\), where
\(r_{\mathrm{foc}}\) varies over the evenly spaced Monte Carlo grid
\(-.90,-.85,\ldots,.90\). Changing this bounded Pearson correlation changes the
strength and direction of association without changing the feature scale. The
symmetric range covers most of the possible values but excludes
\(\lvert r_{\mathrm{foc}}\rvert=1\), where no residual variation remains. We fixed the
parameterization, range, grid resolution, reference contexts, candidate rules,
and repetition count before generating the revised Monte Carlo results.

The decision study contains seven Gaussian Bayes rules with equal covariance.
Each rule assumes one of the context correlations
\(\widetilde r_m\in\{-.75,-.50,-.25,0,.25,.50,.75\}\) and uses the fixed score
\[
 \frac{2r_s}{1-r_s^2}X^{(s)}
 +\frac{2\widetilde r_m}{1-\widetilde r_m^2}X^{(p)},
\]
followed by a logistic link. The coefficients therefore follow from the
declared source correlations rather than manual tuning. The symmetric grid,
spaced by .25, includes a rule that ignores the context-specific feature and
avoids nearly deterministic source settings. These simulations are
methodological test beds. They are not synthetic genomic datasets or resampled
versions of the TE study.

\emph{Methods.}
Before each replay, we generate the complete set of examples and dependency
roots. Using the full generated frame, we calculate the exact root-balanced
Brier-loss difference for every model pair, the robust regret of every rule,
and the exact optimum. We then hide all labels and model losses from the
acquisition procedure.

The coverage design has three contexts and ten prediction rules. Each context
contains 250 dependency roots with an average of ten examples per root. The
latent-Gaussian ICC takes values \(0,.1,.3,.5\), and each resulting cell has
500 repetitions. The decision design has eight contexts, seven prediction
rules, and 100 roots per context, again with an average of ten examples per
root. It uses 100 repetitions at each of 37 correlations in the changing
context. Both randomized-output designs set \(\alpha=.05\), \(\rho=.25\),
and \(\epsilon=.05\), and use seed family 42.

In the coverage study, \(\gamma=(-1.8,0,1.8)\),
\(\operatorname{sd}(U)=\sqrt{\mathrm{ICC}}\), and
\(\operatorname{sd}(\varepsilon)=\sqrt{1-\mathrm{ICC}}\). It therefore varies
dependence within roots. The decision study instead varies one standardized
context association. The main design deliberately gives each context the same
number of roots and places each root in only one context. It does not examine
roots spanning several contexts, irregular support, or extreme target weights.

Within each repetition, all six acquisition rules use the same generated frame
and the same root order within each stratum.

\emph{Performance measures.}
We record whether all coordinate intervals cover simultaneously, whether every
exact robust-regret minimizer remains in the confidence set, and whether the
procedure certifies or exhausts the frame. We also record the numbers of roots
and examples revealed, confidence-set size, the exact finite-frame robust
regret of the selected model, and its excess above the optimum. Binary rates
use 95\% Wilson intervals. Continuous means for individual rules and paired
differences between rules use normal 95\% Monte Carlo intervals based on
repetition-level standard errors. Each summary is a marginal estimate for one
rule.

We construct two fixed-budget references using the number of roots acquired by
certificate-directed A-HRMS. The non-adaptive fixed-sample HRMS reference takes
a balanced prefix that does not depend on the acquisition policy and uses a paired
root-level jackknife-bootstrap with 999 replicates. The hidden-outcome Neyman
reference begins with two roots per context. It assigns each remaining root to
the context that maximizes \(V_e/[n_e(n_e+1)]\), where \(V_e\) is the sum of
the complete-frame root-level variances across all candidate pairs and \(n_e\)
is the number of roots already assigned to context \(e\). Neither
reference has its own stopping time or gives a lower bound on the cost of
certification.

We define ``anytime joint coverage'' to mean that every fixed coordinate covers
its finite-frame mean at every inspected time. All six acquisition rules
achieved this observed coverage in every coverage frame and at every ICC value:
each covered all pairwise-loss coordinates at every inspection in all 500
repetitions (95\% Wilson lower bound .9924). Because no rule failed, this result
is consistent with conservative confidence sequences but does not distinguish
the policies.

All decision frames were certifiable, and all rules certified at every
evaluated value of the focal-context correlation. Differences in their mean
acquisition cost and selected-model robust regret were small compared with the
effect of changing \(r_{\mathrm{foc}}\). These finite Monte Carlo results do not prove exact
long-run coverage or establish a lower bound on efficiency.

\paragraph{Retrospective randomized output at \(\epsilon=.05\).}
Across 5,700 frames, six paired acquisition policies, and three certification targets, all
102,600 run-by-target combinations met their targets and retained observed
anytime simultaneous coverage. Along the certificate-directed path, meeting the
set-wide, single-pure, and optimized-mixture targets used 98.47\%, 96.30\%,
and 95.85\% of roots in the coverage design. In the decision design they used
98.15\%, 95.30\%, and 93.48\%. Thus randomization saved .46 and 1.82 percentage
points relative to single-pure certification. The mixture's mean exact robust
regret was .01255 in the coverage design and .01135 in the decision design,
with mean excess over the full-frame mixed optimum of .00030 and .00767. All
were below .05. The selected pure model had lower mean regret in the decision
design (.00597), so mixture certification provides an earlier tolerance guarantee,
not uniformly better point performance.

\begin{figure}[htbp]
  \centering
  \includegraphics[width=.68\linewidth]{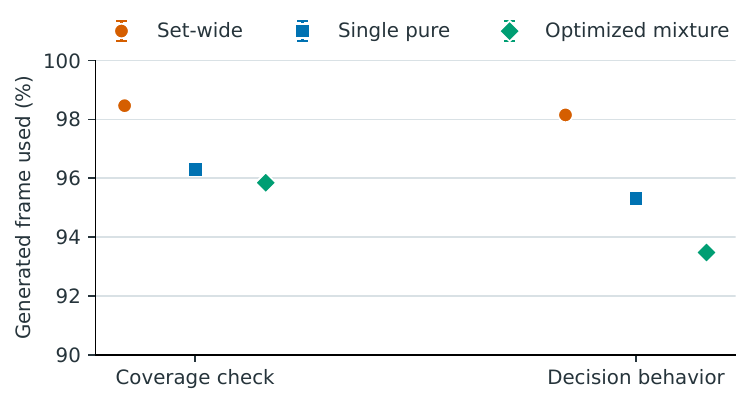}
  \caption{\textbf{Randomized-output certification in the two generated-data
  designs.} Points report mean fractions of artificial roots used along the
  certificate-directed path at \(\epsilon=.05\); error bars are normal 95\%
  Monte Carlo intervals. These simulations support the validity and behavioral
  analyses but are separate from the biological replays in Figure~\ref{fig:mixed-contracts}.}
  \label{fig:mixed-simulations}
\end{figure}

\paragraph{Supplementary matched-budget analysis.}

For context, we report the matched-budget results at \(\epsilon=.02\). At
these A-HRMS budgets, all three matched-budget
selectors had mean robust regret .01322 in the coverage frames and selected an
exact minimizer. In the decision frames, their mean regrets rounded to .00585.
Mean excess robust regret was \(1.24\times10^{-5}\) for A-HRMS,
\(1.97\times10^{-5}\) for balanced fixed-sample HRMS, and
\(1.91\times10^{-5}\) for hidden-outcome Neyman allocation. These values are
retained only as supplementary appendix context.

\paragraph{Mixed signatures and localized certificate drivers.}
Each frame in this diagnostic contains 240 roots, four contexts labeled A--D,
six candidates, and roots with all six pairs of contexts as signatures: AB, AC,
AD, BC, BD, and CD. The balanced design assigns 40 roots to each signature. The
irregular design assigns 60 roots each to AB, AC, and BC and 20 each to AD, BD,
and CD. Four specialist model comparisons are either spread across all four
contexts, partly concentrated, or concentrated entirely in D. Before adding
noise, their complete-frame robust supports are scaled to .012. We fixed the
design, 100 repetitions per cell, six policies, seeds, and interpretation
before calculating the results.

All 3,600 policy runs certified and achieved observed anytime joint coverage.
A-HRMS nevertheless used 238--239 of the 240 roots. Its largest mean reduction
relative to frame-proportional acquisition was .408 percentage points in the
half-concentrated irregular cell (paired normal 95\% Monte Carlo interval
\([.382,.434]\) percentage points). This small difference gives no evidence that
mixed-context roots or localized drivers of certification make the current
acquisition rule substantially more efficient under these confidence bounds.

\section{RxRx1 computational replay}
\label{app:rxrx1}

Design and interpretation rules were fixed
before candidate predictions were evaluated against labels in the official test partition. The
retrospective \(\epsilon=.05\) randomized-output replay reused the frozen
predictions and evaluation frame. The provenance and training history of the
supplied embeddings are not documented well enough to verify that their
representation learning was independent of the official test data. We
therefore treat RxRx1 only as a computational illustration of grouped
evaluation, not as external validation or evidence of cross-domain transfer.

\subsection{Data, units, and chronology}

RxRx1 contains fluorescence-microscopy images from 51 experimental batches,
four cell types, and perturbations using small interfering RNA (siRNA)
\citep{sypetkowski2023rxrx1}. We used the 30 positive-control siRNAs that appear
on every plate and the supplied fixed, 128-dimensional embedding of each
imaging site. This subset contained 12,194 sites from 6,097 wells. Only the
official training partition was used for model development; it contributed
7,888 sites from 3,944 wells. The official test partition contributed the
remaining 4,306 sites from 2,153 wells.

One imaging site is an evaluation item, and its well is the dependency root.
Every well contains exactly two sites. Cell types are the represented
environments, while complete experiments form the split blocks used to prevent
experiment-level leakage between selection and audit. Within each cell type,
we sorted the official test experiments and alternated them between selection
and untouched audit. Both partitions contained nine experiments: selection
contained 1,079 wells and audit contained 1,074. U2OS had only two official
test experiments, leaving one in each partition. This provided too little
experiment-level support for conclusions about transfer within U2OS, so those
results were treated as descriptive.

For model development, complete training experiments within each cell type were
assigned round-robin to three folds. We then refit every candidate on all
official training experiments and fixed its predicted probabilities for every
official test site. Selection used 200 shared randomized well orders generated
separately within each cell-type stratum. We sealed the canonical A-HRMS
decision from the first order before summarizing audit losses.

\subsection{Loss and two candidate-library arms}

For \(K_{\mathrm{cls}}=30\) classes, let \(p_{im}\in\Delta^{K_{\mathrm{cls}}}\)
be candidate \(m\)'s class-probability vector at site \(i\), with component
\(p_{imc}\), and let \(y_i\) be the observed class. The normalized Brier loss is
\[
 \ell_{im}=\frac12\sum_{c=1}^{K_{\mathrm{cls}}}
 \{p_{imc}-\mathbf 1(y_i=c)\}^2\in[0,1].
\]
Here \(\mathbf 1(\cdot)\) is the indicator function. Because this loss lies in
\([0,1]\), the A-HRMS theorem applies without
modification. We standardize features using training sites only. The natural
library contains six classifiers: nearest centroid, distance-weighted
15-nearest-neighbor, multinomial logistic regression, Gaussian naive Bayes,
random forest, and a multilayer perceptron (MLP) with one hidden layer. The
localized library contains six multinomial logistic regressions. They use
pooled weights, equal emphasis across cell types, or one of four prespecified
cell-type emphasis schemes. The emphasis factor is fixed at four and is not
tuned using selection cost.

Fixed settings were 15 neighbors for kNN, inverse regularization strength .1
for multinomial logistic regression, variance smoothing \(10^{-8}\) for naive
Bayes, 200 trees with minimum leaf size two for random forest, and one 64-unit
hidden layer for the MLP. Localized logistic regressions used inverse
regularization strength 1. Development-fold and final-refit seeds were
\(42+f\) and 42, respectively.

The randomized-output replay uses \(\alpha=.05\), \(\rho=.25\),
\(\epsilon=.05\), and ten initial wells per cell type. Within a repetition, all
target and policy comparisons share the same fixed predictions and well orders.

\subsection{Results and interpretation}

\paragraph{Retrospective randomized output at \(\epsilon=.05\).}
Section~\ref{sec:te} reports the certification costs. Mixture-directed
acquisition used 74.87\% and 79.25\% of wells in the natural and localized
libraries, while round robin used 72.58\% and 75.53\%. On untouched audit,
mixture regrets were .00703 and .00155, compared with zero for both selected
pure models; all met \(\epsilon=.05\).

\paragraph{Original stricter-tolerance set-wide replay at \(\epsilon=.02\).}
Under the initial \(\epsilon=.02\) set-wide specification preceding the
retrospective \(\epsilon=.05\) reanalysis on the same frozen predictions and
200 well orders, round robin used 91.75\% and 92.89\% of wells versus 99.05\%
and 97.51\% for A-HRMS in the natural and localized libraries, respectively;
all runs certified. These values are supplementary context for the later
randomized-output analysis.

A transparent prediction-model evaluation requires evaluation data to remain
separate from model training and representation learning
\citep{collins2024tripodai}. The provenance of the supplied embeddings is not
documented well enough for us to verify that their construction was independent
of the evaluation data. We therefore treat the audit results only as a fixed
computational replay, not as external validation or evidence of cross-domain
transfer.

The classification task distinguishes siRNA treatment identities rather than
inferring gene-specific mechanisms. RxRx1 also cautions that a single siRNA per
gene is insufficient for gene-specific conclusions. Finally, treating wells as
independently acquirable units is optimistic as a model of prospective
experimental cost. In practice, assays may need to be run or revealed at the
plate or batch level, and the replay does not include the cost of generating
the supplied embeddings.

\section{Reproducibility, reporting scope, and limitations}
\label{app:reproducibility}

\paragraph{Code and compute environment.}
Source code, frozen protocols, and reproducibility verification tools are
publicly available at \url{https://github.com/daa46/hrms}.
All analyses ran CPU-only on an Ubuntu 24.04.4 workstation with an Intel Core
Ultra 7 155H and 30~GiB of memory. The retrospective \(\epsilon=.05\) TE, simulation,
and RxRx1 runs took 4~h 10~min, 4~h 36~min, and 2~h 11~min, respectively, using
six to eight workers.

\paragraph{Limitations, ethics, and intended use.}
\label{app:scope-reporting}

The Monte Carlo intervals measure variation across acquisition orders, while
the root-bootstrap intervals measure resampling variation within a finite
partition. Neither replaces independent biological replication. The TE study
reveals labels and losses retrospectively for predictions that were already
fixed; it is not an operational annotation or assay workflow. Counts of roots,
fragments, bases, predictions, and shared or candidate-specific feature
computations describe different aspects of computational burden. None is a
universal measure of acquisition cost.

\paragraph{Genomic design.}
Because split blocks are defined by sequence homology and allocated intact
across partitions, the held-out rows are not a probability sample of the
complete coordinate-eligible population. Each observation is a Repeat Browser
annotation fragment rather than a reconstructed insertion, so one insertion
may contribute several observations. RepeatMasker family and subfamily names
are annotation categories, not direct measurements of evolutionary origin.
The leakage controls also do not establish that different split blocks are
biologically independent.

The largest connected block in Table~\ref{tab:te-split} contains 6,714 roots,
spans all eight families, and includes 5,578 of the 6,000 sampled Alu fragments
(93.0\%). Because blocks must remain intact, the whole block was assigned to
training. This preserves the leakage constraint and some held-out support for
each family, but moves the partition sizes away from their nominal targets.
Results for held-out Alu fragments are therefore conditional on the relatively
small number of Alu roots outside this block.

The cCRE annotation-overlap label describes overlap with a regulatory
annotation derived from biochemical signatures. It does not establish
cell-type-specific activity, enhancer function, or a causal effect of TE
sequence. A negative annotation-overlap label does not imply biological
inactivity, and the strict-negative diagnostic cannot exclude every unmeasured
form of regulatory activity. The classifiers may rely on GC content, fragment
length, family composition, or host-flanking sequence rather than a TE-specific
regulatory motif. The external analysis has additional limitations:
observations from the source studies may be dependent, there is no matched
genomic null, and the exact-allele matching procedure may fail to recognize
equivalent representations of complex variants.

\end{document}